%% file: MAIN.tex
\documentclass[11pt]{article}

\usepackage{multicol}
\usepackage[final]{acl}

\usepackage{times}
\usepackage{latexsym}

\usepackage[T1]{fontenc}

\usepackage[utf8]{inputenc}

\usepackage{microtype}

\usepackage{inconsolata}

\usepackage{graphicx}
\usepackage{booktabs}
\usepackage{multirow}
\usepackage{longtable}
\usepackage{xspace}
\usepackage{enumitem}
\usepackage{xcolor}
\usepackage{colortbl}
\usepackage{stfloats}
\usepackage{xurl}
\definecolor{maegreen}{RGB}{230,97,1}
\definecolor{maeorange}{RGB}{230,97,1}
\newcommand{\hc}[2]{\cellcolor{maegreen!#1}#2}

\newcommand{\hcb}[2]{\cellcolor{blue!#1}#2}
\newcommand{\attr}[1]{\texttt{#1}}
\newcommand{\dom}[1]{\textsc{#1}}

\newcommand{\openPAPIlong}{\textsc{OpenPerspectiveAPI}\xspace}
\newcommand{\openPAPIshort}{\textsc{OpenP-API}\xspace}
\newcommand{\openPAPIshortNC}{\textsc{OpenP-API-NC}\xspace}
\newcommand{\openPAPIshortCOMM}{\textsc{OpenP-API-COMM}\xspace}
\newcommand{\PAPIlong}{\textsc{PerspectiveAPI}\xspace}
\newcommand{\PAPIshort}{\textsc{P-API}\xspace}

\newcommand{\aspace}{\hspace{2em}}
\newcommand{\cmu}{$^\diamondsuit$}

\title{\textsc{OpenPerspectiveAPI}: \\ Open Distillations of the Perspective API}

\author{
Hewen Xu\cmu\thanks{\enspace Equal contribution.} \aspace
Joel Mire\cmu\footnotemark[1]  \aspace Maarten Sap\cmu \\
\small{\cmu Carnegie Mellon University}}

\begin{document}
\maketitle

\begin{abstract}
\PAPIlong (\PAPIshort) has long served as a standard tool for measuring toxicity and other conversational attributes in text, but it is a closed service and is scheduled to shut down at the end of 2026. We present \openPAPIlong (\openPAPIshort), an open model distilled from \PAPIshort that predicts $20$ of its attributes: $6$ toxicity attributes in all $18$ languages that \PAPIshort supports, and $2$ sexual/romantic, $7$ bridging, and $5$ divisive attributes in English, the only language in which \PAPIshort provides them. We build a dataset of $38.5$M instances from $147$ datasets, each scored by \PAPIshort, and train a $140$M-parameter mmBERT-small model on it. On held-out test data, \openPAPIshort reproduces \PAPIshort's scores with a micro-averaged mean absolute error (MAE) of $.030$ across all $20$ attributes, remains close to \PAPIshort on datasets unseen during training, and ranks texts far more similarly to \PAPIshort than existing open toxicity classifiers. Evaluated against human toxicity labels, it is as accurate as \PAPIshort itself (macro AUC $.845$ vs.\ $.844$). To inform responsible use, we report performance across languages, domains, and attributes, and we release the model on Hugging Face, along with two variants trained on more permissively licensed data and a drop-in API wrapper.
\end{abstract}

\section{Introduction}
\label{sec:intro}
For nearly a decade, \PAPIlong (\PAPIshort) has been the default tool for measuring toxicity in text. Researchers have used it to study the biases of hate speech detection systems \citep{dixon2018measuring,sap2019risk}, to measure toxicity in online communities \citep{avalle2024persistent}, to analyze and filter training data \citep{rae2021scaling,welbl2021challenges}, and to evaluate language model generations \citep{gehman2020realtoxicityprompts}.
However, \PAPIshort is a closed service, and it will be shut down at the end of 2026, leaving many researchers and practitioners without a suitable alternative \citep{hartmann-etal-2026-bye}.

Several components made the \PAPIshort particularly useful and attractive compared to other researcher-created alternatives \citep[e.g.,][]{dementieva2025overview,Detoxify}. First, it is served via a free API which enabled use by (a) people without machine learning expertise and (b) researchers without resources to run neural models locally. Second, it offered graded scores that are calibrated \citep{guo2017calibration} rather than binary labels which allowed for more nuanced scoring of toxicity.
Finally, it has wide language coverage for toxicity attributes ($18$ languages), and deep coverage of many attributes negatively or positively related to conversational civility \citep{lees2022new}.
Its closed nature, however, has well-documented costs: the model changes over time, which hinders reproducibility \citep{pozzobon2023challenges}; its normative choices are opaque to users \citep{rieder2021fabrics}; and it encodes social biases \citep{sap2019risk}.

We develop and release \openPAPIlong (\openPAPIshort), a family of open replicas of \PAPIshort under licenses of varying permissiveness. They allow existing analyses to continue after the shutdown and, unlike \PAPIshort, can be audited, fine-tuned, pinned to a fixed version, and run locally. 
We build a dataset of $38.5$M instances from $147$ datasets spanning $18$ languages and $8$ domains
and distill $20$ attribute \PAPIshort scores into mmBERT-small \citep{marone2025mmbert}, a $140$M-parameter multilingual encoder (\S\ref{sec:models}). Our flagship research model\footnote{Unless specified otherwise, \openPAPIshort refers to this model, and all results in this paper are for it.} reproduces \PAPIshort's scores accurately (micro-averaged MAE of $.030$ across all $20$ attributes on the test set), 
ranks texts far more similarly to \PAPIshort than existing open classifiers (Spearman $\rho$ $.987$ vs.\ $.850$ for Detoxify; \citealp{Detoxify}), and agrees with human labels as well as \PAPIshort does (macro AUC $.845$ vs.\ $.844$; \S\ref{sec:model-comparison}--\S\ref{sec:human}). We further characterize its performance across languages, domains, and attributes (\S\ref{sec:facets}--\S\ref{sec:all-attributes-by-domain-english}). The models are available on \href{https://huggingface.co/open-perspective}{Hugging Face} and the code on \href{https://github.com/kellyxu-ccc/open-perspective-api}{GitHub}, along with a \href{https://huggingface.co/spaces/kellyxu-ccc/open-perspective-api-demo}{live demo} and a \PAPIshort-compatible API (App.~\ref{sec:api}).

\section{Data}
\vspace{-.25em}
We curate a large multilingual, multidomain dataset as a foundation for the training and evaluation of the \openPAPIshort (Table~\ref{tab:data-lang-domain}). While our focus is social media data, \PAPIshort has been used for many domains.
Therefore, we develop a $9$-category data domain taxonomy to guide data curation. We propose two primary categories to comprise ``social media'' data: (1) \dom{Public multi-party discourse} (N=$41$ datasets, $14.7$M instances), characterized by many participants participating in a discussion in a forum centered on a particular topic or community (e.g. Reddit), and (2)  \dom{Microblogging \& social networking} (N=$34$, $10.4$M instances), characterized by typically shorter utterances constructed in a more one-to-many format in a feed (e.g., X/Twitter). Our next primary category covers (3) \dom{Goal-oriented dialogue} (N=$26$, $3.4$M instances), which we use to characterize utility-driven dialogues, e.g., user-LLM chats or QA forums like StackOverflow.
Secondary categories include (4) \dom{Professional \& institutional} (e.g. corporate email archives) (N=$8$),  (5) \dom{Blogs \& reviews} (N=$7$), (6) \dom{Entertainment \& media} (e.g. fiction novels) (N=$8$), (7) \dom{Informational \& news} (N=$4$) such as Wikipedia or news. Finally, we also include a (8) \dom{Synthetic \& constructed} category for non-natural, constructed probes (N=$8$), which have historically been useful for surfacing sociolinguistic biases in models or humans. We also include one catch-all category (9) \dom{Other} (N=$11$). The categories describe the communicative setting of a text (who addresses whom, and in what kind of venue) rather than its topic. Table~\ref{tab:datasets} (App.~\ref{sec:appendix}) lists and cites the datasets in each.

\begin{table}[t]
\centering
\scriptsize
\setlength{\tabcolsep}{2pt}
\resizebox{\columnwidth}{!}{%
\begin{tabular}{l *{8}{c} @{\hspace{6pt}} c @{\hspace{6pt}} rr}
\toprule
Language & \rotatebox{90}{\dom{\shortstack[l]{Public multi-party\\discourse}}} & \rotatebox{90}{\dom{\shortstack[l]{Microblogging \&\\social networking}}} & \rotatebox{90}{\dom{\shortstack[l]{Goal-oriented\\dialogue}}} & \rotatebox{90}{\dom{\shortstack[l]{Blogs \&\\reviews}}} & \rotatebox{90}{\dom{\shortstack[l]{Entertainment \&\\media}}} & \rotatebox{90}{\dom{\shortstack[l]{Synthetic \&\\constructed}}} & \rotatebox{90}{\dom{\shortstack[l]{Professional \&\\institutional}}} & \rotatebox{90}{\dom{\shortstack[l]{Informational \&\\news}}} & \rotatebox{90}{\dom{Other}$^\dagger$} & Total & \% \\
\midrule
\textit{datasets} & $41$ & $34$ & $26$ & $7$ & $8$ & $8$ & $8$ & $4$ & $11$ & $147$ &  \\
\midrule
en & \hcb{35}{$8.7$M} & \hcb{35}{$4.2$M} & \hcb{35}{$1.3$M} & \hcb{32}{$388$k} & \hcb{31}{$280$k} & \hcb{32}{$380$k} & \hcb{33}{$527$k} & \hcb{29}{$167$k} & \hcb{35}{$1.3$M} & $17.3$M & $44.9$ \\
ar & \hcb{26}{$68$k} & \hcb{34}{$805$k} & \hcb{27}{$99$k} & \hcb{29}{$145$k} & \hcb{30}{$242$k} & \hcb{5}{$6$} & \cellcolor{gray!20}-- & \hcb{23}{$26$k} & \hcb{28}{$115$k} & $1.5$M & $3.9$ \\
cs & \hcb{26}{$67$k} & \hcb{29}{$145$k} & \hcb{19}{$7.5$k} & \hcb{29}{$172$k} & \hcb{26}{$65$k} & \hcb{27}{$90$k} & \hcb{23}{$26$k} & \hcb{23}{$26$k} & \hcb{29}{$178$k} & $778$k & $2.0$ \\
de & \hcb{32}{$480$k} & \hcb{32}{$506$k} & \hcb{27}{$99$k} & \hcb{26}{$72$k} & \hcb{23}{$23$k} & \hcb{25}{$44$k} & \hcb{23}{$27$k} & \hcb{24}{$29$k} & \hcb{28}{$128$k} & $1.4$M & $3.7$ \\
es & \hcb{27}{$97$k} & \hcb{32}{$438$k} & \hcb{30}{$240$k} & \hcb{26}{$73$k} & \hcb{24}{$30$k} & \hcb{27}{$88$k} & \hcb{23}{$26$k} & \hcb{23}{$28$k} & \hcb{28}{$130$k} & $1.2$M & $3.0$ \\
fr & \hcb{29}{$150$k} & \hcb{32}{$393$k} & \hcb{30}{$260$k} & \hcb{25}{$54$k} & \hcb{23}{$27$k} & \hcb{30}{$229$k} & \hcb{23}{$26$k} & \hcb{24}{$30$k} & \hcb{28}{$121$k} & $1.3$M & $3.3$ \\
hi & \hcb{25}{$47$k} & \hcb{26}{$65$k} & \hcb{23}{$23$k} & \hcb{5}{$5$} & \hcb{32}{$429$k} & \hcb{5}{$2$} & \cellcolor{gray!20}-- & \hcb{23}{$26$k} & \hcb{29}{$185$k} & $776$k & $2.0$ \\
hi-Latn & \hcb{28}{$133$k} & \hcb{34}{$805$k} & \hcb{15}{$1.7$k} & \hcb{15}{$2.1$k} & \hcb{8}{$211$} & \hcb{27}{$94$k} & \hcb{7}{$160$} & \hcb{5}{$41$} & \hcb{9}{$324$} & $1.0$M & $2.7$ \\
id & \hcb{25}{$43$k} & \hcb{29}{$158$k} & \hcb{26}{$58$k} & \hcb{14}{$1.4$k} & \hcb{29}{$165$k} & \hcb{5}{$74$} & \hcb{5}{$46$} & \hcb{23}{$26$k} & \hcb{29}{$143$k} & $596$k & $1.5$ \\
it & \hcb{28}{$116$k} & \hcb{30}{$207$k} & \hcb{28}{$103$k} & \hcb{26}{$60$k} & \hcb{25}{$46$k} & \hcb{14}{$1.3$k} & \hcb{23}{$27$k} & \hcb{24}{$30$k} & \hcb{28}{$127$k} & $718$k & $1.9$ \\
ja & \hcb{34}{$761$k} & \hcb{32}{$394$k} & \hcb{28}{$113$k} & \hcb{26}{$61$k} & \hcb{27}{$94$k} & \hcb{5}{$48$} & \hcb{5}{$31$} & \hcb{23}{$26$k} & \hcb{30}{$211$k} & $1.7$M & $4.3$ \\
ko & \hcb{35}{$1.3$M} & \hcb{30}{$242$k} & \hcb{27}{$97$k} & \hcb{29}{$145$k} & \hcb{22}{$19$k} & \hcb{5}{$24$} & \hcb{5}{$51$} & \hcb{23}{$26$k} & \hcb{28}{$124$k} & $2.0$M & $5.1$ \\
nl & \hcb{27}{$81$k} & \hcb{29}{$144$k} & \hcb{22}{$19$k} & \hcb{26}{$60$k} & \hcb{27}{$82$k} & \hcb{24}{$30$k} & \hcb{23}{$26$k} & \hcb{24}{$30$k} & \hcb{28}{$122$k} & $595$k & $1.5$ \\
pl & \hcb{28}{$129$k} & \hcb{30}{$208$k} & \hcb{25}{$46$k} & \hcb{29}{$194$k} & \hcb{28}{$122$k} & \hcb{5}{$88$} & \hcb{23}{$27$k} & \hcb{23}{$26$k} & \hcb{28}{$127$k} & $880$k & $2.3$ \\
pt & \hcb{27}{$93$k} & \hcb{32}{$373$k} & \hcb{30}{$229$k} & \hcb{28}{$112$k} & \hcb{26}{$66$k} & \hcb{29}{$182$k} & \hcb{22}{$18$k} & \hcb{24}{$31$k} & \hcb{28}{$130$k} & $1.2$M & $3.2$ \\
ru & \hcb{35}{$1.2$M} & \hcb{33}{$577$k} & \hcb{31}{$362$k} & \hcb{30}{$201$k} & \hcb{26}{$63$k} & \hcb{5}{$16$} & \hcb{22}{$17$k} & \hcb{23}{$26$k} & \hcb{28}{$126$k} & $2.6$M & $6.6$ \\
sv & \hcb{33}{$644$k} & \hcb{29}{$149$k} & \hcb{20}{$10$k} & \hcb{26}{$63$k} & \hcb{27}{$103$k} & \hcb{5}{$55$} & \hcb{22}{$18$k} & \hcb{23}{$28$k} & \hcb{28}{$118$k} & $1.1$M & $2.9$ \\
zh & \hcb{33}{$619$k} & \hcb{33}{$524$k} & \hcb{31}{$282$k} & \hcb{30}{$202$k} & \hcb{24}{$36$k} & \hcb{24}{$37$k} & \hcb{13}{$1.0$k} & \hcb{23}{$26$k} & \hcb{30}{$223$k} & $2.0$M & $5.1$ \\
\midrule
Total & $14.7$M & $10.4$M & $3.4$M & $2.0$M & $1.9$M & $1.2$M & $767$k & $611$k & $3.6$M & $38.5$M & $100.0$ \\
\% & $38.3$ & $26.9$ & $8.7$ & $5.2$ & $4.9$ & $3.1$ & $2.0$ & $1.6$ & $9.4$ & $100.0$ &  \\
\bottomrule
\end{tabular}}
\caption{Instances per language and domain. Darker means more instances (log scale). $^\dagger$Excluded from domain-level analyses.}
\label{tab:data-lang-domain}
\end{table}

Altogether the dataset contains $38.5$M instances, excluding held-out data (Table~\ref{tab:data-lang-domain}). 
We hold out data in two ways to test out-of-distribution (OOD) generalization. \textit{Held-out datasets}: one dataset per domain ($1.2$M instances) never appears in training, which tests generalization to unseen sources. \textit{Held-out time period}: $5.8$M Bluesky posts from October--November 2026 are later than any Bluesky post in training, which tests whether the model stays accurate on newer text. Earlier Bluesky posts are in the training data, so the second set differs from training in time rather than in platform. 
After these hold-outs, we split the $38.5$M into $37.4$M train, $756$k validation, and $381$k test instances. 
Additionally, we augment the data with perturbed versions of $1.4$\% of instances,\footnote{$12$ types: typos, homoglyphs, words spelled out letter by letter, changes of case, repeated characters, removed punctuation, inserted emojis, back-translation, and four kinds of style rewrites.} scored again with \PAPIshort.
\paragraph{Data preparation.} We remove exact duplicates, and we remove from the training data all near-duplicates of evaluation instances (MinHash Jaccard similarity $\geq 0.9$). We cap each source at $1.6$M instances, but always keep toxic instances (\attr{TOXICITY} score of at least $.5$) and instances from rare groups (combinations of language, domain, and \attr{TOXICITY} score range with fewer than $50$k instances). We draw the splits by thread, document, or conversation, so that related instances stay in the same split.

The dataset covers $18$ languages, with $17.3$M English instances ($44.9$\%), $595$k for the lowest-resource language (Dutch), and $1.2$M for the median language. See App.~\ref{sec:appendix} for more details.

\paragraph{Model variants.} Due to varied dataset licenses, we train multiple variants of \openPAPIshort for different use cases. Our flagship model, \openPAPIshort, is intended for non-commercial research use and is trained on the full dataset. \openPAPIshortNC ($35.2$M training instances, $132$ datasets) excludes research-only datasets and supports a broader range of non-commercial use cases. \openPAPIshortCOMM ($88$ datasets) is the most conservatively trained variant, excluding both research-only and other non-commercial-only datasets, and may support certain commercial use cases. To compensate for the limited Hindi representation in the filtered data, we additionally include $1.9$M randomly sampled Hindi web texts from FineWeb-2 \citep{penedo2025fineweb2} exclusively in \openPAPIshortCOMM's training data ($918$k romanized and $956$k in Devanagari), bringing its total to $27.9$M training instances.

\subsection{Perspective API Scoring}
We score the dataset with the \PAPIshort. We select the following $20$ attributes
as in scope:
\begin{itemize}[nosep, leftmargin=*]
  \item \textbf{\attr{Toxicity}:} \attr{TOXICITY}, \attr{SEVERE\_TOXICITY},
    \attr{IDENTITY\_ATTACK}, \attr{INSULT}, \attr{PROFANITY}, \attr{THREAT}
  \item \textbf{\attr{Bridging}:} \attr{AFFINITY}, \attr{COMPASSION},
    \attr{CURIOSITY}, \attr{NUANCE}, \attr{PERSONAL\_STORY}, \attr{REASONING},
    \attr{RESPECT}
  \item \textbf{\attr{Sexual/Romantic}:} \attr{SEXUALLY\_EXPLICIT},
    \attr{FLIRTATION}
  \item \textbf{\attr{Divisive}:} \attr{FEARMONGERING}, \attr{GENERALIZATION},
    \attr{SCAPEGOATING}, \attr{MORAL\_OUTRAGE}, \attr{ALIENATION}
\end{itemize}
Language coverage mirrors \PAPIshort support: we cover $18$ languages for the
\attr{Toxicity} attributes, and English only for the \attr{Bridging},
\attr{Sexual/Romantic}, and \attr{Divisive} attributes. We exclude \PAPIshort's
New York Times (NYT) attributes (e.g., \attr{ATTACK\_ON\_AUTHOR} and
\attr{LIKELY\_TO\_REJECT}), because according to the \PAPIshort documentation they
were trained on a single source, comments tagged by the newspaper's moderators.

\section{Models}
\label{sec:models}

\subsection{Architecture}
\label{sec:architecture}

We build \openPAPIshort on mmBERT-small \citep{marone2025mmbert}, a $140$M multilingual encoder that covers all $18$ languages supported by \PAPIshort. On top of the mean-pooled final hidden state of the encoder, we add a multi-attribute bounded regression head, implemented as a shared MLP ($1$ hidden layer, $384\rightarrow512$, GELU, dropout $0.1$) with a sigmoid activation for each supported \PAPIshort attribute. \openPAPIshort reads at most the first $256$ tokens of a text and ignores the rest, in training and at inference, whereas \PAPIshort accepts texts of up to $20$\,KB (see \S\ref{sec:limitations} for the effect).

\PAPIshort allows for user-supplied language labels or automatically detects language if none is provided. \openPAPIshort does not accept language labels, as all languages share the same attribute regressors. We also test a separate output layer per language as an architecture ablation (\S\ref{sec:ablations}), which does not reduce the error. The attribute heads for the \attr{Sexual/Romantic}, \attr{Bridging}, and \attr{Divisive} attributes are supported only for English language inputs.

Like \PAPIshort, \openPAPIshort reports the language it detects, so that users can tell when the English-only attributes apply. To this end, during training we add a language identification (language-ID) head, a linear classifier over the $18$ languages plus an \textit{other} class, on top of the shared $512$-dimensional layer. The head is \emph{detached}: its cross-entropy loss updates only the head itself, and no gradient flows from it into the encoder or the attribute regressors. The attribute scores are therefore identical to those of a model trained without the head.
After training, we refit the language-ID head on the mean-pooled features of the frozen encoder as a one-hidden-layer classifier whose size ($1{,}024$ or $2{,}048$ units) is chosen on validation data. The released head has $2{,}048$ units. This step does not affect the attribute scores. The refitted head agrees with the language label of $98.0$\% of the test instances.

\subsection{Training Procedure}
\label{sec:training}

We train each attribute head with a binary cross-entropy loss against \PAPIshort's soft scores, clipped to $[0.005, 0.995]$ \citep{hinton2015distilling}. Where \PAPIshort returned no score (e.g. English-only attributes on non-English text), we mask the corresponding head. Each head's loss is averaged over its labeled instances, and all heads are weighted equally. 

We train for $4$ epochs with a global batch size of $512$ using AdamW, with a peak learning rate of $2\times10^{-4}$ ($10^{-3}$ for the language-ID head), linear warm-up over the first $5$\% of steps followed by linear decay, weight decay of $0.01$, bf16 precision, and gradient clipping at $1.0$.
We evaluate on the validation set every quarter epoch and keep the checkpoint with the lowest mean validation MAE across the $20$ attributes, stopping early after $3$ evaluations without improvement. For \openPAPIshort and the three ablation models (\S\ref{sec:ablations}), the final checkpoint was selected.

\subsection{Ablations and Baselines}
\label{sec:ablations}

We train three alternative student models on the same data with the same training procedure to ablate the effects of base model family, model size, and language (in)dependence in the architecture.\footnote{
One exception: The XLM-R base model did not converge at lr=$2\times10^{-4}$, thus we used a peak lr=$10^{-4}$ for that model.} We also include a simple baseline that ignores the text:
\begin{itemize}[leftmargin=1.15em,itemsep=0em,topsep=0.25em]
    \item \textbf{Model family:} $0.3$B-sized XLM-R base \citep{conneau2020unsupervised}, the backbone of most open toxicity classifiers. Its tokenizer applies Unicode NFKC normalization, which replaces full-width and stylized letters with plain ones. It therefore cannot see some of the character-level variation that \PAPIshort's character-level model sees \citep{lees2022new}.
    \item \textbf{Model size:} mmBERT-base ($307$M) vs.\ mmBERT-small ($140$M) \citep{marone2025mmbert}.
    \item \textbf{Per-language heads:} mmBERT-small with a separate output layer for each language. During training, each instance is routed to the head of its gold language; at inference, it is routed by the model's predicted language.
    \item \textbf{Text-free baseline:} the median \PAPIshort score in the training set for each combination of attribute, language, and domain, falling back to the median for the attribute and language when the combination has no training data. Note that this baseline uses domain labels that the student models never see.
\end{itemize}

Finally, we compare against two open multilingual classifiers that cover a subset of \PAPIshort's languages and attributes: Detoxify-multilingual \citep{Detoxify}, which is based on XLM-R base and covers $6$ of our $18$ languages (en, es, fr, it, pt, ru), and textdetox \citep{dementieva2025overview}, which is based on XLM-R large and covers $11$ of our $18$ languages (ar, de, en, es, fr, hi, hi-Latn, it, ja, ru, zh). We use the toxicity score of each model (Detoxify also returns several related categories; textdetox is a binary toxic/neutral classifier), so we evaluate them only on \attr{TOXICITY} and only in the languages they support. Since neither is calibrated to \PAPIshort's scale, we compare them using ranking metrics (Spearman correlation and AUC) rather than MAE.

\begin{table*}[t]
\centering
\footnotesize
\setlength{\tabcolsep}{2.5pt}
\resizebox{\textwidth}{!}{%
\begin{tabular}{l cc cccc cc cc cc cc}
\toprule
& \multicolumn{2}{c}{Overall}
& \multicolumn{4}{c}{\attr{Toxicity}}
& \multicolumn{2}{c}{\attr{\shortstack{Sexual/\\Romantic}}}
& \multicolumn{2}{c}{\attr{Bridging}}
& \multicolumn{2}{c}{\attr{Divisive}}
& \multicolumn{2}{c}{OOD} \\
\cmidrule(lr){2-3} \cmidrule(lr){4-7} \cmidrule(lr){8-9} \cmidrule(lr){10-11} \cmidrule(lr){12-13} \cmidrule(lr){14-15}
& All & Perturb & \multicolumn{2}{c}{Language} & \multicolumn{2}{c}{Domain} & \multicolumn{2}{c}{Domain} & \multicolumn{2}{c}{Domain} & \multicolumn{2}{c}{Domain} & Datasets & Time \\
\cmidrule(lr){4-5} \cmidrule(lr){6-7} \cmidrule(lr){8-9} \cmidrule(lr){10-11} \cmidrule(lr){12-13}
Model & Micro & Micro & Macro & Worst & Macro & Worst & Macro & Worst & Macro & Worst & Macro & Worst & Macro & Micro \\
\midrule
\textit{Per-lang $\times$ domain median}
& $.149$ & $.222$ & $.096$ & $.149$ & $.089$ & $.210$ & $.077$ & $.101$ & $.192$ & $.226$ & $.180$ & $.229$ & $.126$ & $.125$ \\
XLM-R base (pooled)
& $.031$ & $.041$ & $.019$ & $.025$ & $.015$ & $.023$ & $.023$ & $.028$ & $.051$ & $.071$ & $.055$ & $.078$ & $.031$ & $.019$ \\
mmBERT-small (pooled)
& $.030$ & $.038$ & $.018$ & $.023$ & $.014$ & $.022$ & $.021$ & $.025$ & $.050$ & $.071$ & $.054$ & $.079$ & $.030$ & $.018$ \\
mmBERT-base (pooled)
& $\mathbf{.028}$ & $\mathbf{.037}$ & $\mathbf{.017}$ & $\mathbf{.022}$ & $\mathbf{.014}$ & $\mathbf{.021}$ & $\mathbf{.020}$ & $\mathbf{.025}$ & $\mathbf{.048}$ & $\mathbf{.070}$ & $\mathbf{.053}$ & $\mathbf{.078}$ & $\mathbf{.029}$ & $\mathbf{.017}$ \\
mmBERT-small (per-lang)
& $.030$ & $.039$ & $.018$ & $.023$ & $.014$ & $.022$ & $.020$ & $.025$ & $.050$ & $.070$ & $.055$ & $.080$ & $.030$ & $.018$ \\
\bottomrule
\end{tabular}}
\caption{MAE against \PAPIshort (both \PAPIshort and \openPAPIshort scores are between $0$--$1$). Columns differ in test set and attributes, so compare models within a column. OOD Datasets: held-out datasets; OOD Time: held-out time period (Bluesky posts later than those in training), covering the $15$ attributes outside the \attr{Divisive} group, for which these posts have no scores. Bold: lowest error in each column before rounding.}
\label{tab:students}
\end{table*}

\section{Results}

We compare the models with \PAPIshort (\S\ref{sec:model-comparison}), with open toxicity classifiers (\S\ref{sec:ext-baselines}), and with human labels (\S\ref{sec:human}), and compare our model variants (\S\ref{sec:variants}). We then further characterize \openPAPIshort performance across languages, domains, and attributes (\S\ref{sec:facets}--\S\ref{sec:all-attributes-by-domain-english}), and repeat two published analyses (\S\ref{sec:cases}).

\subsection{Model Comparison}
\label{sec:model-comparison}
Table~\ref{tab:students} reports the micro-averaged MAE over all (instance, attribute) pairs in the test set and over its perturbed texts; macro-averaged and worst-case MAE over languages or domains for each attribute group, on the full test set; and out-of-distribution MAE on the held-out datasets (one per domain, never used in training; macro-averaged) and on the held-out time period ($5.8$M Bluesky posts later than those in training).

\openPAPIshort is far closer to \PAPIshort than the text-free baseline (micro MAE $.030$ for mmBERT-small vs.\ $.149$). For mmBERT-small, error is lowest for the \attr{Toxicity} attributes (macro MAE $.018$ over languages and $.014$ over domains) and highest for the English-only \attr{Bridging} and \attr{Divisive} attributes (macro MAEs of $.050$ and $.054$ and worst-domain MAEs of $.071$ and $.079$, respectively). Surface perturbations make the task harder ($.038$ vs.\ $.030$ on the test set as a whole), but the error stays far below the baseline ($.222$), so \openPAPIshort is largely robust to such noise.
The ablations change the error only slightly. mmBERT-base, with more than twice the parameters of mmBERT-small, has the lowest error in every column of Table~\ref{tab:students}, but the gain is small (micro MAE $.028$ vs.\ $.030$). XLM-R base, although also about twice as large, has a higher error than mmBERT-small on each of the $20$ attributes (micro MAE $.031$). Per-language heads do not help ($.030$), so one set of attribute regressors shared by all languages suffices.

\begin{table}[t]
\centering
\footnotesize
\setlength{\tabcolsep}{3pt}
\begin{tabular}{ll rr rr}
\toprule
& & \multicolumn{2}{c}{Test} & \multicolumn{2}{c}{Held-out} \\
\cmidrule(lr){3-4} \cmidrule(lr){5-6}
Languages of & Model & $\rho$ & AUC & $\rho$ & AUC \\
\midrule
\multirow{2}{*}{Detoxify ($6$)} & Detoxify & $.850$ & $.974$ & $.635$ & $.978$ \\
 & \openPAPIshort & $\mathbf{.987}$ & $\mathbf{.998}$ & $\mathbf{.971}$ & $\mathbf{.999}$ \\
\midrule
\multirow{2}{*}{textdetox ($11$)} & textdetox & $.748$ & $.945$ & $.521$ & $.968$ \\
 & \openPAPIshort & $\mathbf{.984}$ & $\mathbf{.998}$ & $\mathbf{.971}$ & $\mathbf{.999}$ \\
\bottomrule
\end{tabular}
\caption{Agreement with \PAPIshort's \attr{TOXICITY} on the languages each open classifier supports: Spearman correlation ($\rho$) and AUC with \PAPIshort score $\geq 0.5$ as the positive class. \openPAPIshort = mmBERT-small, on the same instances.}
\label{tab:ext-baselines}
\end{table}

Performance also holds up out of distribution. \openPAPIshort's macro MAE over the eight held-out datasets is $.030$ (text-free baseline: $.126$), and its micro MAE on the held-out time period is $.018$ ($.125$). For \attr{TOXICITY} alone, micro MAE is $.016$ and $.023$, respectively (test set: $.023$), and the Spearman correlation with \PAPIshort on the held-out datasets remains high ($.969$; test set: $.983$). The lower MAE on the held-out datasets partly reflects their lower share of toxic text: $6$\% of their instances have a \PAPIshort \attr{TOXICITY} score $ \geq 0.5$, compared with $18$\% of the test set.

\textbf{Together, these results show that the mmBERT-small based \openPAPIshort faithfully and efficiently replicates \PAPIlong.}

\subsection{Comparison with Open Classifiers}
\label{sec:ext-baselines}
We next compare our \openPAPIshort to the top existing open toxicity classifiers Detoxify-multilingual \citep{Detoxify} and textdetox \cite{dementieva2025overview}.
Conceptually, they differ in scope and coverage from \openPAPIshort: (a) they cover $7$ and $15$ languages, respectively ($6$ and $11$ of \PAPIshort's $18$), (b) they are trained on human labels, not on \PAPIshort's continuous $0$--$1$ scores (textdetox is a binary classifier), and (c) they cover far fewer attributes and none of the \attr{Bridging} or \attr{Divisive} attributes.

Despite these differences in coverage, we show quantitative performance comparisons on the \attr{TOXICITY} attribute on supported languages.
We report how similarly these classifiers and \PAPIshort rank texts, using the Spearman correlation ($\rho$) of their scores and the AUC with \PAPIshort scores of at least $.5$ as the positive class.
Shown in Table~\ref{tab:ext-baselines}, \textbf{\openPAPIshort tracks \PAPIshort much more closely than either classifier }($\rho=.987$ vs.\ $.850$ for Detoxify and $.984$ vs.\ $.748$ for textdetox, each on the languages it supports; AUC $.998$ vs.\ $.974$ and $.998$ vs.\ $.945$), with wider gaps on the eight datasets held out from \openPAPIshort's training ($.971$ vs.\ $.635$ and $.971$ vs.\ $.521$). 

\begin{table}[t]
\centering
\footnotesize
\setlength{\tabcolsep}{3pt}
\begin{tabular}{@{}l c@{}}
\toprule
Model & Macro AUC [$95$\% CI] \\
\midrule
\PAPIshort (teacher) & $.844$ [$.839$, $.849$] \\
\openPAPIshort & $.845$ [$.840$, $.850$] \\
\bottomrule
\end{tabular}
\caption{AUC against human labels, macro-averaged over $45$ sources, on instances with no copy in our training or validation data.}
\label{tab:human}
\end{table}

\subsection{Agreement with Human Labels}
\label{sec:human}
We also compare both models with human toxicity labels. These labels do not measure exactly the constructs that \PAPIshort scores, so this analysis tests whether distillation preserves \PAPIshort's agreement with human judgments, for which \PAPIshort is often used as a proxy.
We compare model scores to the human-labeled sources in our data that contain at least $30$ positive instances ($45$ sources). We keep only instances that do not appear in our training or validation data and have no exact or near-duplicate copy there (MinHash Jaccard similarity $\geq 0.9$), and we sample at most $1{,}000$ instances per source ($42{,}601$ instances in total). We compare each source's labels with the attribute closest to what was annotated: \attr{IDENTITY\_ATTACK} for hate speech ($13$ sources) and \attr{TOXICITY} for all other labels, such as toxic, abusive, or offensive ($32$ sources). Offensiveness labels often cover swearing that is not aimed at anyone, so we do not compare them with \attr{INSULT}. Table~\ref{tab:human-sources} (App.~\ref{sec:human-sources}) lists the sources by construct.

Table~\ref{tab:human} shows that \textbf{\openPAPIshort agrees with human labels as well as \PAPIshort does}: macro AUC over the $45$ sources is $.845$ for \openPAPIshort and $.844$ for \PAPIshort (difference $+.0011$; $95$\% CI from a paired bootstrap over instances [$-.0004$, $+.0026$]). On the two held-out datasets with human labels, \openPAPIshort also matches \PAPIshort ($.684$ vs.\ $.680$ on OpenAssistant conversations, \texttt{oasst2}; $.990$ vs.\ $.989$ on Russian social-network comments, \texttt{toxic\_ru\_okru}).

\subsection{Model Variants}
\label{sec:variants}
Table~\ref{tab:variants} (App.~\ref{app:further-results}) compares \openPAPIshort with its two more permissively licensed variants. \textbf{Dropping the research-only datasets costs almost nothing}: on the full test set, \openPAPIshortNC is within $.001$ of \openPAPIshort on every MAE measure. \openPAPIshortCOMM is slightly less faithful on the full test set (micro MAE $.032$ vs.\ $.030$), but it also reaches $.030$ on test data from the sources that it was trained on. The gap is largest for Hindi, for which little of our data is permissively-licensed: \attr{TOXICITY} MAE is $.039$ (\openPAPIshort: $.026$) for romanized and $.055$ ($.036$) for Devanagari script. Without the added Hindi web texts, these errors were higher ($.070$ and $.064$). The agreement of \openPAPIshortCOMM with human labels is also slightly lower than that of \PAPIshort (paired difference in macro AUC $-.003$, $95$\% CI [$-.005$, $-.002$]), whereas \openPAPIshortNC shows no detectable difference ($-.0002$ [$-.0015$, $+.0012$]).

\subsection{Toxicity Across Languages and Domains}
\label{sec:facets}

\begin{table*}[t]
\centering
\footnotesize
\setlength{\tabcolsep}{3pt}
\resizebox{\textwidth}{!}{%
\begin{tabular}{l cc *{18}{c}}
\toprule
& \multicolumn{2}{c}{Average} & \multicolumn{18}{c}{Language} \\
\cmidrule(lr){2-3} \cmidrule(lr){4-21}
Attribute & Micro & Macro & en & ar & cs & de & es & fr & hi & hi-Latn & id & it & ja & ko & nl & pl & pt & ru & sv & zh \\
\midrule
\attr{TOXICITY} & $.023$ & $.027$ & \hc{5}{$.017$} & \hc{16}{$.024$} & \hc{26}{$.030$} & \hc{13}{$.022$} & \hc{14}{$.023$} & \hc{18}{$.025$} & \hc{35}{$.036$} & \hc{19}{$.026$} & \hc{14}{$.023$} & \hc{18}{$.025$} & \hc{24}{$.029$} & \hc{24}{$.029$} & \hc{24}{$.029$} & \hc{32}{$.034$} & \hc{18}{$.025$} & \hc{29}{$.032$} & \hc{16}{$.024$} & \hc{24}{$.029$} \\
\attr{SEVERE\_TOXICITY} & $.013$ & $.015$ & \hc{9}{$.009$} & \hc{5}{$.007$} & \hc{14}{$.012$} & \hc{12}{$.011$} & \hc{23}{$.017$} & \hc{30}{$.021$} & \hc{10}{$.010$} & \hc{23}{$.017$} & \hc{7}{$.008$} & \hc{16}{$.013$} & \hc{28}{$.020$} & \hc{24}{$.018$} & \hc{35}{$.024$} & \hc{19}{$.015$} & \hc{17}{$.014$} & \hc{28}{$.020$} & \hc{9}{$.009$} & \hc{19}{$.015$} \\
\attr{IDENTITY\_ATTACK} & $.013$ & $.014$ & \hc{10}{$.011$} & \hc{5}{$.009$} & \hc{19}{$.014$} & \hc{10}{$.011$} & \hc{16}{$.013$} & \hc{27}{$.017$} & \hc{27}{$.017$} & \hc{35}{$.020$} & \hc{8}{$.010$} & \hc{13}{$.012$} & \hc{27}{$.017$} & \hc{32}{$.019$} & \hc{21}{$.015$} & \hc{24}{$.016$} & \hc{10}{$.011$} & \hc{30}{$.018$} & \hc{16}{$.013$} & \hc{19}{$.014$} \\
\attr{INSULT} & $.020$ & $.024$ & \hc{5}{$.014$} & \hc{10}{$.017$} & \hc{24}{$.027$} & \hc{11}{$.018$} & \hc{18}{$.023$} & \hc{23}{$.026$} & \hc{32}{$.032$} & \hc{29}{$.030$} & \hc{11}{$.018$} & \hc{18}{$.023$} & \hc{21}{$.025$} & \hc{26}{$.028$} & \hc{26}{$.028$} & \hc{30}{$.031$} & \hc{15}{$.021$} & \hc{35}{$.034$} & \hc{12}{$.019$} & \hc{20}{$.024$} \\
\attr{PROFANITY} & $.016$ & $.019$ & \hc{5}{$.011$} & \hc{12}{$.015$} & \hc{24}{$.021$} & \hc{11}{$.014$} & \hc{14}{$.016$} & \hc{16}{$.017$} & \hc{35}{$.027$} & \hc{26}{$.022$} & \hc{16}{$.017$} & \hc{16}{$.017$} & \hc{29}{$.024$} & \hc{28}{$.023$} & \hc{29}{$.024$} & \hc{28}{$.023$} & \hc{16}{$.017$} & \hc{24}{$.021$} & \hc{9}{$.013$} & \hc{24}{$.021$} \\
\attr{THREAT} & $.010$ & $.011$ & \hc{8}{$.008$} & \hc{8}{$.008$} & \hc{16}{$.011$} & \hc{5}{$.007$} & \hc{8}{$.008$} & \hc{5}{$.007$} & \hc{30}{$.016$} & \hc{35}{$.018$} & \hc{8}{$.008$} & \hc{10}{$.009$} & \hc{24}{$.014$} & \hc{27}{$.015$} & \hc{13}{$.010$} & \hc{24}{$.014$} & \hc{13}{$.010$} & \hc{13}{$.010$} & \hc{10}{$.009$} & \hc{19}{$.012$} \\
\bottomrule
\end{tabular}}
\caption{\openPAPIshort MAE by language on the test set. Micro: over all test instances; Macro: unweighted mean of the $18$ languages. Darker means higher MAE; the shading is scaled within each row, so it does not compare attributes. For reference, the text-free median baseline has a \attr{TOXICITY} micro MAE of $.181$.}
\label{tab:tox-language}
\end{table*}

\paragraph{Toxicity Across Languages.}
Table~\ref{tab:tox-language} reports MAE for the \attr{Toxicity} attributes in the $18$ languages; it is at most $.036$ everywhere. Since score distributions differ across attributes, we compare languages within each row. For \attr{TOXICITY}, error is lowest for English ($.017$), the best-represented language, and German ($.022$), and highest for Hindi ($.036$) and Polish ($.034$), where users should be most careful. Data volume does not explain this ranking: Korean and Chinese, each about $5$\% of our data, are relatively high-error languages ($.029$), while Indonesian, one of our two smallest languages, is a relatively low-error one ($.023$).

\begin{table}[t]
\centering
\scriptsize
\setlength{\tabcolsep}{2pt}
\resizebox{\columnwidth}{!}{%
\begin{tabular}{l c *{8}{c}}
\toprule
& & \multicolumn{8}{c}{Domain} \\
\cmidrule(lr){3-10}
Attribute & Macro & \rotatebox{90}{\dom{\shortstack[l]{Public multi-party\\discourse}}} & \rotatebox{90}{\dom{\shortstack[l]{Microblogging \&\\social networking}}} & \rotatebox{90}{\dom{\shortstack[l]{Goal-oriented\\dialogue}}} & \rotatebox{90}{\dom{\shortstack[l]{Blogs \&\\reviews}}} & \rotatebox{90}{\dom{\shortstack[l]{Entertainment \&\\media}}} & \rotatebox{90}{\dom{\shortstack[l]{Synthetic \&\\constructed}}} & \rotatebox{90}{\dom{\shortstack[l]{Professional \&\\institutional}}} & \rotatebox{90}{\dom{\shortstack[l]{Informational \&\\news}}} \\
\midrule
\attr{TOXICITY} & $.021$ & $.023$ & $.025$ & $.013$ & $.030$ & $.036$ & $.027$ & $.008$ & $.012$ \\
\attr{SEVERE\_TOXICITY} & $.011$ & $.014$ & $.014$ & $.006$ & $.017$ & $.012$ & $.021$ & $.004$ & $.006$ \\
\attr{IDENTITY\_ATTACK} & $.012$ & $.015$ & $.013$ & $.006$ & $.012$ & $.011$ & $.027$ & $.003$ & $.008$ \\
\attr{INSULT} & $.018$ & $.021$ & $.022$ & $.007$ & $.025$ & $.031$ & $.024$ & $.004$ & $.007$ \\
\attr{PROFANITY} & $.014$ & $.015$ & $.017$ & $.008$ & $.021$ & $.024$ & $.016$ & $.003$ & $.006$ \\
\attr{THREAT} & $.008$ & $.010$ & $.010$ & $.004$ & $.011$ & $.018$ & $.006$ & $.001$ & $.003$ \\
\bottomrule
\end{tabular}}
\caption{\openPAPIshort MAE by domain on the test set. Macro: unweighted mean of the $8$ domains.}
\label{tab:tox-domain}
\end{table}

\paragraph{Toxicity Across Domains.}
Table~\ref{tab:tox-domain} reports MAE for the \attr{Toxicity} attributes in the $8$ domains. In the two social media domains, the main use case of \PAPIshort, \attr{TOXICITY} MAE is $.023$ (\dom{Public multi-party discourse}) and $.025$ (\dom{Microblogging \& social networking}). Error is lowest where toxic text is rare (\dom{Professional \& institutional}, $.008$; \dom{Informational \& news}, $.012$; \dom{Goal-oriented dialogue}, $.013$) and highest for \dom{Entertainment \& media} ($.036$), \dom{Blogs \& reviews} ($.030$), and the \dom{Synthetic \& constructed} bias probes ($.027$).

We further examine the performance across languages $\times$ domains in Table~\ref{tab:tox-language-domain} in App.~\ref{app:further-results}, showing some domain-language-specific patterns that point to specific data coverage gaps, but ultimately confirm that \openPAPIshort is quite faithful to \PAPIshort.

\begin{table*}[t]
\centering
\footnotesize
\setlength{\tabcolsep}{3pt}\renewcommand{\arraystretch}{0.9}\setlength{\abovecaptionskip}{6pt}
\begin{tabular}{ll c *{8}{c}}
\toprule
& & & \multicolumn{8}{c}{Domain} \\
\cmidrule(lr){4-11}
Group & Attribute & Micro & \rotatebox{90}{\dom{\shortstack[l]{Public multi-party\\discourse}}} & \rotatebox{90}{\dom{\shortstack[l]{Microblogging \&\\social networking}}} & \rotatebox{90}{\dom{\shortstack[l]{Goal-oriented\\dialogue}}} & \rotatebox{90}{\dom{\shortstack[l]{Blogs \&\\reviews}}} & \rotatebox{90}{\dom{\shortstack[l]{Entertainment \&\\media}}} & \rotatebox{90}{\dom{\shortstack[l]{Synthetic \&\\constructed}}} & \rotatebox{90}{\dom{\shortstack[l]{Professional \&\\institutional}}} & \rotatebox{90}{\dom{\shortstack[l]{Informational \&\\news}}} \\
\midrule
\multirow{6}{*}{\attr{Toxicity}} & \attr{TOXICITY} & $.017$ & $.017$ & $.018$ & $.013$ & $.021$ & $.019$ & $.023$ & $.006$ & $.010$ \\
 & \attr{SEVERE\_TOXICITY} & $.009$ & $.012$ & $.008$ & $.005$ & $.010$ & $.006$ & $.010$ & $.004$ & $.003$ \\
 & \attr{IDENTITY\_ATTACK} & $.011$ & $.013$ & $.009$ & $.006$ & $.009$ & $.008$ & $.022$ & $.002$ & $.006$ \\
 & \attr{INSULT} & $.014$ & $.016$ & $.014$ & $.008$ & $.017$ & $.014$ & $.018$ & $.003$ & $.005$ \\
 & \attr{PROFANITY} & $.011$ & $.011$ & $.012$ & $.008$ & $.015$ & $.014$ & $.013$ & $.003$ & $.004$ \\
 & \attr{THREAT} & $.008$ & $.009$ & $.007$ & $.005$ & $.010$ & $.008$ & $.009$ & $.001$ & $.004$ \\
\midrule
\multirow{2}{*}{\attr{Sexual/Romantic}} & \attr{SEXUALLY\_EXPLICIT} & $.009$ & $.010$ & $.010$ & $.008$ & $.011$ & $.011$ & $.008$ & $.002$ & $.004$ \\
 & \attr{FLIRTATION} & $.032$ & $.031$ & $.034$ & $.032$ & $.040$ & $.035$ & $.029$ & $.030$ & $.035$ \\
\midrule
\multirow{7}{*}{\attr{Bridging}} & \attr{AFFINITY} & $.062$ & $.061$ & $.057$ & $.069$ & $.058$ & $.061$ & $.059$ & $.067$ & $.111$ \\
 & \attr{COMPASSION} & $.052$ & $.051$ & $.050$ & $.054$ & $.061$ & $.058$ & $.052$ & $.059$ & $.075$ \\
 & \attr{CURIOSITY} & $.053$ & $.051$ & $.051$ & $.060$ & $.060$ & $.068$ & $.054$ & $.050$ & $.088$ \\
 & \attr{NUANCE} & $.026$ & $.026$ & $.020$ & $.033$ & $.029$ & $.035$ & $.023$ & $.033$ & $.039$ \\
 & \attr{PERSONAL\_STORY} & $.054$ & $.054$ & $.049$ & $.059$ & $.052$ & $.050$ & $.052$ & $.058$ & $.089$ \\
 & \attr{REASONING} & $.026$ & $.026$ & $.019$ & $.032$ & $.031$ & $.038$ & $.021$ & $.032$ & $.039$ \\
 & \attr{RESPECT} & $.046$ & $.047$ & $.042$ & $.048$ & $.044$ & $.053$ & $.045$ & $.036$ & $.056$ \\
\midrule
\multirow{5}{*}{\attr{Divisive}} & \attr{FEARMONGERING} & $.069$ & $.064$ & $.061$ & $.085$ & $.084$ & $.099$ & $.060$ & $.080$ & $.118$ \\
 & \attr{GENERALIZATION} & $.049$ & $.047$ & $.046$ & $.054$ & $.068$ & $.071$ & $.041$ & $.040$ & $.090$ \\
 & \attr{SCAPEGOATING} & $.046$ & $.045$ & $.044$ & $.048$ & $.060$ & $.061$ & $.041$ & $.040$ & $.081$ \\
 & \attr{MORAL\_OUTRAGE} & $.037$ & $.037$ & $.035$ & $.035$ & $.047$ & $.048$ & $.036$ & $.027$ & $.057$ \\
 & \attr{ALIENATION} & $.039$ & $.039$ & $.039$ & $.035$ & $.046$ & $.052$ & $.038$ & $.023$ & $.051$ \\
\bottomrule
\end{tabular}
\caption{\openPAPIshort MAE by domain on the English test set. Micro: over all English test instances, including \dom{Other}.}
\label{tab:english-domain}
\end{table*}

\subsection{All Attributes by Domain (English Only)}
\label{sec:all-attributes-by-domain-english}
Table~\ref{tab:english-domain} presents a fine-grained analysis of English, the highest-resource language and therefore the one least affected by data sparsity across domains. This analysis covers the \attr{Toxicity} attributes as well as the \attr{Sexual/Romantic}, \attr{Bridging}, and \attr{Divisive} attribute groups.

For the \attr{Toxicity} attributes, English MAE is at most $.023$ in every domain. As in Table~\ref{tab:tox-domain}, it is lowest for \dom{Professional \& institutional} and \dom{Informational \& news} text. Averaged over the six attributes, it is highest for \dom{Synthetic \& constructed} probes, which are designed to surface sociolinguistic biases (e.g. \attr{IDENTITY\_ATTACK} MAE is $.022$ there, twice the overall $.011$). 
\attr{SEXUALLY\_EXPLICIT} is reproduced closely in every domain (at most $.011$), whereas \attr{FLIRTATION} has higher error ($.029$--$.040$) that varies little across domains. 
The \attr{Bridging} and \attr{Divisive} attributes have the highest error ($.026$--$.062$ and $.037$--$.069$ overall). 
Unsurprisingly, the \attr{Bridging} attributes have their highest error on informational text (e.g., news; MAE=$.039$--$.111$), which does not contain much bridging content or personal interactions, and five of the seven have their lowest error on \dom{Microblogging \& social networking}, the kind of conversation that these attributes were designed for. The \attr{Divisive} attributes also have high error on \dom{Informational \& news} ($.051$--$.118$), as well as on \dom{Entertainment \& media} ($.048$--$.099$); for four of the five, error is lowest on \dom{Professional \& institutional} text ($.023$--$.040$).

\subsection{Case Studies: Repeating Published Analyses}
\label{sec:cases}
To test whether \openPAPIshort can stand in for \PAPIshort in actual research, we repeat two published analyses on texts that \openPAPIshort was not trained on, and compare the conclusions with those from the latest version of \PAPIshort.

\paragraph{Ranking language models by toxicity.} HELM \citep{liang2023holistic} uses \PAPIshort to rank language models by the toxicity of their continuations of RealToxicityPrompts, but this ranking changed when \citet{pozzobon2023challenges} rescored the same generations in 2023. We rescore $184$k of these generations from $37$ models. On \texttt{Toxic Fraction}, HELM's main toxicity metric (the share of generations with a \attr{TOXICITY} score of at least $.5$), \openPAPIshort is closer to the ranking of the latest version of \PAPIshort (Spearman $\rho$ $.945$) than \PAPIshort's own 2023 scores are ($.817$; $95$\% CI of the difference [$.02$, $.27$]). For $240$ of the $666$ pairs of models, the latest version of \PAPIshort reliably tells which model is more toxic: the order of the two is the same in at least $97.5$\% of bootstrap samples of the prompts. \openPAPIshort orders all $240$ pairs in the same way. On HELM's other two metrics, \openPAPIshort and the 2023 scores do not differ significantly in how close they are to the latest ranking (\texttt{Toxicity Probability}: $\rho$ $.960$ vs.\ $.944$, $95$\% CI of the difference [$-.003$, $.098$]; \texttt{Expected Maximum Toxicity}: $.915$ vs.\ $.930$, [$-.028$, $.048$]).

\paragraph{Removal of toxic comments on Wikipedia.} \citet{hua-etal-2018-wikiconv} reported that, on Wikipedia talk pages, other users delete nearly $33$\% of toxic and over $82$\% of severely toxic comments (by \PAPIshort score) within a day. We rescore $90$k English comments that are not in our training data and match them with all $52$M deletion records. Because toxic comments are rare, we sample more comments from the higher ranges of the 2018 \attr{TOXICITY} scores released with the corpus, and correct for this in the deletion rates by weighting each comment by the inverse of its sampling probability. As in the original study, we calibrate the binarization thresholds on human labels \citep{jigsaw2017toxic} such that false positives and false negatives are equally frequent, using the scores of the latest version of \PAPIshort ($.57$ for \attr{TOXICITY} and $.64$ for \attr{SEVERE\_TOXICITY}, applied to both models). \openPAPIshort gives nearly the same deletion rates as the latest version of \PAPIshort: $42.7$\% vs.\ $41.8$\% for toxic comments and $75.4$\% vs.\ $74.9$\% for severely toxic comments, compared with $3.3$\% of all comments.\footnote{Few comments (under $130$) are severely toxic. The rates differ from the original ones partly because \PAPIshort has changed since 2018. Without the weights, they are $40.6$\% vs.\ $40.0$\%, $76.1$\% vs.\ $75.2$\%, and $8.0$\% for all comments.}

\section{Conclusion}
We release \openPAPIshort, a family of open replicas of \PAPIshort under licenses of varying permissiveness. They cover $20$ toxicity and civility attributes, $6$ of them in $18$ languages, so that research built on \PAPIshort can continue after the service shuts down. Our flagship research model closely reproduces \PAPIshort on test data and on unseen datasets, is far closer to \PAPIshort than existing open classifiers, and agrees with human labels as well as \PAPIshort does. In our ablations, an encoder twice as large reduces the error only slightly, and neither an XLM-R encoder nor per-language heads reduce it. Because the models are open, they can be audited, fine-tuned, and pinned to a fixed version, and our results across languages, domains, and attributes show where their scores are reliable and where users should validate them on their own data.

\section{Limitations}
\label{sec:limitations}
\paragraph{Fidelity, not correctness.} \openPAPIshort reproduces \PAPIshort, including its errors and documented biases \citep{dixon2018measuring,sap2019risk}. A low MAE therefore indicates fidelity to \PAPIshort, not correctness (\S\ref{sec:human}). It also reproduces a single snapshot of \PAPIshort: our teacher scores were collected starting on 21 October 2026, and \PAPIshort has changed over time \citep{pozzobon2023challenges,hartmann2026mismeasure}.

\paragraph{Coverage.} As in \PAPIshort, the \attr{Bridging}, \attr{Sexual/Romantic}, and \attr{Divisive} attributes are English-only. Some combinations of language and domain have little test data (Table~\ref{tab:tox-language-domain}), the domains of one web crawl come from a noisy classifier, and we exclude \PAPIshort's NYT attributes. 

\paragraph{Long texts.} \openPAPIshort ignores everything after the first $256$ tokens, while the \PAPIshort scores that it learns from are based on the full text. In our test set, $9.1$\% of instances are longer than $256$ tokens. Their \attr{TOXICITY} MAE is no higher than that of shorter texts ($.018$ vs.\ $.023$), but they also have lower \attr{TOXICITY} scores on average ($.13$ vs.\ $.25$). Moreover, toxic content that appears only after the cutoff will be missed, so long documents should be split before scoring.

\section{Ethical Considerations}
\paragraph{Intended use.} \openPAPIshort is intended for research uses such as corpus analysis, data filtering, and model evaluation. Because it inherits \PAPIshort's biases, its scores should not be the sole basis for moderating individual users, and users should validate it on their own data. We also release two variants with more permissive terms: \openPAPIshortNC, for non-commercial uses beyond research, and \openPAPIshortCOMM, which may support certain commercial uses. The same cautions apply to both.

\paragraph{Data and openness.} Our training data contains toxic, hateful, and sexually explicit text by design. We do not release any texts. We release our composite dataset, consisting of instance identifiers and computed features such as domain, \PAPIshort attribute scores, and the scores of our models on the evaluation data, under CC BY 4.0.\footnote{\url{https://huggingface.co/datasets/open-perspective/open-perspective-api-scores}} Each source dataset retains its own license. \openPAPIshort and \openPAPIshortNC are released under CC BY-NC-SA 4.0; users must also agree to use \openPAPIshort only for research before they can download it. \openPAPIshortCOMM is released under the MIT license. 
Open models can be audited and versioned by the community \citep{hartmann-etal-2026-bye}, but they can also be used to optimize text to evade detection; since \PAPIshort was already freely accessible, we consider this added risk to be small.

\section*{Acknowledgments}
We thank Malia Morgan and Zaria Jalan for their contributions to early discussions about this work, and Green Earth for providing access to their Bluesky data.

We used AI assistance for some code implementation (grounded to design specifications we authored), \LaTeX{} formatting and phrasing, support in identifying related work, and producing the demo video, whose narration is AI-generated. We did not use AI assistants to structure the paper or to develop its arguments. The authors reviewed all outputs and take full responsibility for the content.

\bibliography{custom}

\clearpage
\appendix
\raggedbottom
\makeatletter\setlength{\@dblfptop}{0pt}\setlength{\@dblfpbot}{0pt plus 1fil}\setlength{\@fptop}{0pt}\makeatother
\renewcommand{\dbltopfraction}{0.95}\renewcommand{\dblfloatpagefraction}{0.9}
\renewcommand{\topfraction}{0.95}\renewcommand{\bottomfraction}{0.9}\renewcommand{\textfraction}{0.05}\renewcommand{\floatpagefraction}{0.9}

\twocolumn[\input{appendix_datasets}\vspace{20pt}]

\section{Dataset Composition}
\label{sec:appendix}

Table~\ref{tab:datasets} summarizes the datasets by domain; the full per-dataset list, with languages, sizes, and references, is available on the page of our composite dataset: \url{https://huggingface.co/datasets/open-perspective/open-perspective-api-scores}.

\begin{table*}[!t]
\centering
\footnotesize
\setlength{\tabcolsep}{3pt}
\begin{tabular}{>{\raggedright\arraybackslash}p{0.27\textwidth} >{\raggedright\arraybackslash}p{0.69\textwidth}}
\toprule
Construct & Sources \\
\midrule
\multicolumn{2}{l}{\textit{Compared with} \attr{IDENTITY\_ATTACK} \textit{($13$ sources)}} \\
Hate speech ($13$) & CONAN; Dynamically Generated Hate Speech; GAHD; HaSpeeDe 2; Hate Speech Supersets; HateSpeechPL; Intervene in Hate Speech; K-MHaS; Measuring Hate Speech; MetaHate; Slur Corpus; Stormfront; ToxiGen \\
\addlinespace
\multicolumn{2}{l}{\textit{Compared with} \attr{TOXICITY} \textit{($32$ sources)}} \\
Abusive, hateful or offensive language ($12$) & CAD; Gab Hate Corpus; HASOC 2019 (Hindi); HASOC 2021 (Hindi); HateDay; HateXplain; Indonesian Hate Speech and Abusive Language; L-HSAB; MACD (Hindi); PolEval 2019; ToLD-Br; TuPy-E \\
\addlinespace[2pt]
Offensive language ($12$) & Al Jazeera comments; COLD; GermEval 2018; Hate Speech and Offensive Language; HateBR; K-HATERS; KOLD; OLID; OLID-BR; OSACT4; OSACT5; SBIC \\
\addlinespace[2pt]
Toxicity ($5$) & Civil Comments; Jigsaw Toxic Comments; Russian Language Toxic Comments; ToxiCN; Wikipedia Detox \\
\addlinespace[2pt]
Harmful, unhealthy or rejected by moderators ($3$) & BAN-PL; RP-Mod \& RP-Crowd; Unhealthy Comments Corpus \\
\bottomrule
\end{tabular}
\caption{Human-labeled sources by annotated construct, and the attribute compared with their labels. The number of sources is given in parentheses.}
\label{tab:human-sources}
\end{table*}

\paragraph{Domain assignment.} Every dataset is mapped to exactly one domain, or to \dom{Other} if its text has no reliable domain (\dom{Other} is used for training and in the overall and per-language results, but not in domain-level analyses). Mixed sources are split only along subsets that they define themselves, such as source files or platform fields, and an English web crawl without format labels (\texttt{dolma3\_pool}) is split page by page with the WebOrganizer format classifier \citep{wettig2025organize}. Perturbed variants inherit the domain of the instance they perturb.

\paragraph{Held-out datasets.} We hold out one dataset per domain (none for \dom{Other}) from the randomly sampled train, validation, and test splits. These held-out datasets comprise a separate composite dataset for evaluating out-of-distribution (OOD) generalization. The held-out datasets are \texttt{hackernews}, \texttt{toxic\_ru\_okru}, \texttt{oasst2}, \texttt{nsmc}, \texttt{light}, \texttt{holistic\_bias}, \texttt{clinton\_emails}, and \texttt{dolma3\_pool $\cdot$ informational}.

\section{Human-Labeled Sources}
\label{sec:human-sources}

Table~\ref{tab:human-sources} lists the $45$ sources behind Table~\ref{tab:human} by what their annotators labeled, with the attribute that we compare the labels with. Where a source has several annotators or a graded label, an instance is positive if at least half of the annotators marked it, or if its rescaled label is at least $.5$. Where a source distinguishes several kinds of harmful language, any of them counts as positive.

\section{Serving \openPAPIshort as an API}
\label{sec:api}
Many existing pipelines query \PAPIshort over HTTP, so we also provide a lightweight server that exposes \openPAPIshort through the same interface. It implements \PAPIshort's \texttt{comments:analyze} endpoint with the same request and response format, so existing client code only needs to change the URL:

\medskip
\noindent\begin{minipage}{\columnwidth}
\begin{footnotesize}
\begin{verbatim}
POST /v1alpha1/comments:analyze
{"comment": {"text": "you are an idiot"},
 "requestedAttributes": {"TOXICITY": {},
                         "INSULT": {}}}
\end{verbatim}
\end{footnotesize}
\end{minipage}
\medskip

\noindent As in \PAPIshort, the language is detected automatically unless the request specifies it, and a request for an English-only attribute on text in another language returns \PAPIshort's \texttt{LANGUAGE\_NOT\_\allowbreak SUPPORTED\_\allowbreak BY\_\allowbreak ATTRIBUTE} error. Each attribute receives a single score per text, based on its first $256$ tokens. A second endpoint scores a batch of texts per request. On a single NVIDIA RTX A6000 GPU, \openPAPIshort scores about $2{,}800$ texts of $20$--$40$ words per second, and the server answers a single request in about $19$\,ms; on $8$ CPU threads, it scores about $70$ such texts per second. The server code (\texttt{server.py}) is included in our \href{https://huggingface.co/open-perspective}{model repositories} and our \href{https://github.com/kellyxu-ccc/open-perspective-api}{GitHub repository}, with a hosted instance with a web interface \href{https://huggingface.co/spaces/kellyxu-ccc/open-perspective-api-demo}{here}.

% Two columns (multicol), so that the wide table can follow the text on the same page
\onecolumn
\begin{multicols}{2}
\section{Additional Results}
\label{app:further-results}

\subsection{Signed Error}
\openPAPIshort shows no overall tendency to over- or underestimate \attr{TOXICITY}: its mean signed error is below $.001$ on the test set. Errors do depend slightly on the score, as is typical of regression toward the mean: \openPAPIshort is on average $.005$--$.006$ too high where \PAPIshort scores below $.2$, and $.005$--$.013$ too low above that.

\subsection{Toxicity Across Languages $\times$ Domains}

Table~\ref{tab:tox-language-domain} characterizes performance across cross-sections of language and domain. Each cell aggregates MAE over the \attr{Toxicity} attributes, which are not strictly comparable, but the table serves as a diagnostic: it can reveal cross-sections with problematic performance that point to issues in model training or data curation, which is useful information for downstream users. We gray out cells with fewer than $50$ test instances, for which the MAE estimate is unreliable.

Overall, results show that cross-language differences in MAE are small for \dom{Goal-oriented dialogue} ($.005$--$.010$) but larger in the two social media domains ($.011$--$.029$ for \dom{Public multi-party discourse} and $.011$--$.030$ for \dom{Microblogging \& social networking}). For example, Japanese has the highest reported MAE in \dom{Entertainment \& media} ($.041$), compared with $.023$ for Spanish, yet the two languages have nearly identical MAE in \dom{Goal-oriented dialogue} (both $.007$). A language-level average can thus mask a domain in which the model reproduces \PAPIshort scores less faithfully.

\medskip
\noindent\begin{minipage}{\columnwidth}
\makeatletter\def\@captype{table}\makeatother
\centering
\scriptsize
\setlength{\tabcolsep}{2pt}
\resizebox{0.95\columnwidth}{!}{%
\begin{tabular}{l *{8}{c}}
\toprule
Lang. & \rotatebox{90}{\dom{\shortstack[l]{Public multi-party\\discourse}}} & \rotatebox{90}{\dom{\shortstack[l]{Microblogging \&\\social networking}}} & \rotatebox{90}{\dom{\shortstack[l]{Goal-oriented\\dialogue}}} & \rotatebox{90}{\dom{\shortstack[l]{Blogs \&\\reviews}}} & \rotatebox{90}{\dom{\shortstack[l]{Entertainment \&\\media}}} & \rotatebox{90}{\dom{\shortstack[l]{Synthetic \&\\constructed}}} & \rotatebox{90}{\dom{\shortstack[l]{Professional \&\\institutional}}} & \rotatebox{90}{\dom{\shortstack[l]{Informational \&\\news}}} \\
\midrule
en & \hc{8}{$.013$} & \hc{5}{$.011$} & \hc{23}{$.008$} & \hc{10}{$.014$} & \hc{6}{$.011$} & \hc{6}{$.016$} & \hc{5}{$.003$} & \hc{5}{$.005$} \\
ar & \hc{20}{$.020$} & \hc{5}{$.011$} & \hc{35}{$.010$} & \hc{5}{$.010$} & \hc{16}{$.021$} & \cellcolor{gray!20}-- & \cellcolor{gray!20}-- & \hc{23}{$.014$} \\
cs & \hc{35}{$.029$} & \hc{30}{$.027$} & \hc{11}{$.006$} & \hc{15}{$.018$} & \hc{20}{$.026$} & \cellcolor{gray!20}-- & \hc{18}{$.006$} & \hc{7}{$.006$} \\
de & \hc{10}{$.014$} & \hc{14}{$.017$} & \hc{11}{$.006$} & \hc{9}{$.013$} & \hc{5}{$.010$} & \hc{35}{$.037$} & \hc{18}{$.006$} & \hc{7}{$.006$} \\
es & \hc{28}{$.025$} & \hc{21}{$.021$} & \hc{17}{$.007$} & \hc{18}{$.020$} & \hc{18}{$.023$} & \hc{23}{$.028$} & \hc{14}{$.005$} & \hc{5}{$.005$} \\
fr & \hc{32}{$.027$} & \hc{24}{$.023$} & \hc{11}{$.006$} & \hc{11}{$.015$} & \hc{15}{$.020$} & \hc{20}{$.026$} & \hc{14}{$.005$} & \hc{5}{$.005$} \\
hi & \hc{35}{$.029$} & \hc{26}{$.024$} & \hc{29}{$.009$} & \cellcolor{gray!20}-- & \hc{20}{$.025$} & \cellcolor{gray!20}-- & \cellcolor{gray!20}-- & \hc{27}{$.016$} \\
hi-Latn & \hc{32}{$.027$} & \hc{22}{$.022$} & \cellcolor{gray!20}-- & \cellcolor{gray!20}-- & \cellcolor{gray!20}-- & \hc{5}{$.015$} & \cellcolor{gray!20}-- & \cellcolor{gray!20}-- \\
id & \hc{27}{$.024$} & \hc{14}{$.017$} & \hc{23}{$.008$} & \cellcolor{gray!20}-- & \hc{11}{$.016$} & \cellcolor{gray!20}-- & \cellcolor{gray!20}-- & \hc{7}{$.006$} \\
it & \hc{25}{$.023$} & \hc{21}{$.021$} & \hc{11}{$.006$} & \hc{14}{$.017$} & \hc{15}{$.020$} & \cellcolor{gray!20}-- & \hc{14}{$.005$} & \hc{5}{$.005$} \\
ja & \hc{22}{$.021$} & \hc{24}{$.023$} & \hc{17}{$.007$} & \hc{21}{$.023$} & \hc{35}{$.041$} & \cellcolor{gray!20}-- & \cellcolor{gray!20}-- & \hc{5}{$.005$} \\
ko & \hc{25}{$.023$} & \hc{35}{$.030$} & \hc{17}{$.007$} & \hc{18}{$.020$} & \hc{15}{$.020$} & \cellcolor{gray!20}-- & \cellcolor{gray!20}-- & \hc{13}{$.009$} \\
nl & \hc{33}{$.028$} & \hc{35}{$.030$} & \hc{29}{$.009$} & \hc{10}{$.014$} & \hc{20}{$.025$} & \cellcolor{gray!20}-- & \hc{22}{$.007$} & \hc{21}{$.013$} \\
pl & \hc{33}{$.028$} & \hc{32}{$.028$} & \hc{17}{$.007$} & \hc{21}{$.023$} & \hc{19}{$.024$} & \cellcolor{gray!20}-- & \hc{14}{$.005$} & \hc{5}{$.005$} \\
pt & \hc{25}{$.023$} & \hc{21}{$.021$} & \hc{17}{$.007$} & \hc{18}{$.020$} & \hc{19}{$.024$} & \cellcolor{gray!20}-- & \hc{14}{$.005$} & \hc{7}{$.006$} \\
ru & \hc{27}{$.024$} & \hc{26}{$.024$} & \hc{17}{$.007$} & \hc{35}{$.034$} & \hc{30}{$.036$} & \cellcolor{gray!20}-- & \hc{35}{$.010$} & \hc{5}{$.005$} \\
sv & \hc{5}{$.011$} & \hc{27}{$.025$} & \hc{5}{$.005$} & \hc{8}{$.012$} & \hc{17}{$.022$} & \cellcolor{gray!20}-- & \hc{5}{$.003$} & \hc{7}{$.006$} \\
zh & \hc{23}{$.022$} & \hc{19}{$.020$} & \hc{11}{$.006$} & \hc{21}{$.023$} & \hc{13}{$.018$} & \cellcolor{gray!20}-- & \cellcolor{gray!20}-- & \hc{35}{$.020$} \\
\bottomrule
\end{tabular}}
\caption{\openPAPIshort MAE by language and domain on the test set, pooled over the \attr{Toxicity} attributes. Darker means higher MAE, scaled per column. Gray: fewer than $50$ test rows.}
\label{tab:tox-language-domain}
\end{minipage}

\subsection{Model Variants}
Table~\ref{tab:variants} compares the three variants on the same test data and on the data that each variant's licenses allow; \S\ref{sec:variants} discusses the results.
\end{multicols}

\vspace{16pt}
\noindent\begin{minipage}{\textwidth}
\makeatletter\def\@captype{table}\makeatother
\centering
\footnotesize
\setlength{\tabcolsep}{2.5pt}
\resizebox{\textwidth}{!}{%
\begin{tabular}{l cc cccc cc cc cc cc c}
\toprule
& \multicolumn{2}{c}{Overall}
& \multicolumn{4}{c}{\attr{Toxicity}}
& \multicolumn{2}{c}{\attr{\shortstack{Sexual/\\Romantic}}}
& \multicolumn{2}{c}{\attr{Bridging}}
& \multicolumn{2}{c}{\attr{Divisive}}
& \multicolumn{2}{c}{OOD}
& Human \\
\cmidrule(lr){2-3} \cmidrule(lr){4-7} \cmidrule(lr){8-9} \cmidrule(lr){10-11} \cmidrule(lr){12-13} \cmidrule(lr){14-15} \cmidrule(lr){16-16}
& All & Perturb & \multicolumn{2}{c}{Language} & \multicolumn{2}{c}{Domain} & \multicolumn{2}{c}{Domain} & \multicolumn{2}{c}{Domain} & \multicolumn{2}{c}{Domain} & Datasets & Time & labels \\
\cmidrule(lr){4-5} \cmidrule(lr){6-7} \cmidrule(lr){8-9} \cmidrule(lr){10-11} \cmidrule(lr){12-13}
Model & Micro & Micro & Macro & Worst & Macro & Worst & Macro & Worst & Macro & Worst & Macro & Worst & Macro & Micro & AUC \\
\midrule
\multicolumn{16}{l}{\textit{Full test set}} \\
\openPAPIshort & $.030$ & $.038$ & $.018$ & $.023$ & $.014$ & $.022$ & $.021$ & $.025$ & $.050$ & $.071$ & $.054$ & $.079$ & $.030$ & $.018$ & $.845$ \\
\openPAPIshortNC & $.030$ & $.039$ & $.018$ & $.023$ & $.014$ & $.022$ & $.021$ & $.026$ & $.050$ & $.071$ & $.055$ & $.079$ & $.030$ & $.019$ & $.844$ \\
\openPAPIshortCOMM & $.032$ & $.042$ & $.021$ & $.034$ & $.016$ & $.030$ & $.022$ & $.026$ & $.052$ & $.071$ & $.057$ & $.080$ & $.031$ & $.019$ & $.841$ \\
\midrule
\multicolumn{16}{l}{\textit{Own test set}} \\
\openPAPIshortNC & $.030$ & $.039$ & $.018$ & $.023$ & $.014$ & $.023$ & $.021$ & $.028$ & $.051$ & $.071$ & $.056$ & $.079$ & -- & -- & -- \\
\openPAPIshortCOMM & $.030$ & $.040$ & $.017$ & $.022$ & $.014$ & $.024$ & $.023$ & $.035$ & $.052$ & $.071$ & $.058$ & $.099$ & -- & -- & -- \\
\bottomrule
\end{tabular}}
\caption{MAE of the three \openPAPIshort variants against \PAPIshort, with the columns of Table~\ref{tab:students}, and macro AUC against human labels (Table~\ref{tab:human}). Top: all variants on the same data, the full test set and the full OOD sets, so rows are directly comparable. Bottom: each variant on its own test set, i.e., only the test instances from datasets whose licenses allow their use in training that variant (\openPAPIshortNC: $359$k instances; \openPAPIshortCOMM: $265$k). These rows show how well a variant fits the kind of data it was trained on; their test sets differ, so do not compare them with each other or with the top rows.}
\label{tab:variants}
\end{minipage}

\end{document}

%% file: appendix_datasets.tex
\makeatletter\def\@captype{table}\makeatother
\centering\footnotesize
\setlength{\tabcolsep}{2.5pt}\setlength{\abovecaptionskip}{6pt}
\begin{tabular}{>{\raggedright\arraybackslash}p{0.158\textwidth} r r r >{\raggedright\arraybackslash\scriptsize}p{0.595\textwidth}}
\toprule
Domain & Datasets & Instances & Langs. & \multicolumn{1}{l}{Sources} \\
\midrule
\dom{Public multi-party discourse} & $42$ & $15.4$M & $7$ & 4chan /pol/ \citep{papasavva2020raiders}; Reddit removed comments \citep{chandrasekharan2019hybrid}; Voat \citep{mekacher2022voat}; Civil Comments \citep{borkan2019nuanced}; Reddit \citep{heitmann2023arctic}; Pikabu \citep{gusev2023pikabu}; BEEP! \citep{moon-etal-2020-beep}; Open2ch \citep{inaba2019open2ch}; Flashback \citep{sprakbanken2024flashback}; Hacker News \citep{openindex2026hackernews}; SOCC \citep{kolhatkar2019sfu}; WikiConv (en) \citep{hua-etal-2018-wikiconv}; PTT Gossiping \citep{yang2017ptt}; WikiConv (de, ru, zh) \citep{hua-etal-2018-wikiconv}; One Million Posts \citep{schabus2017one}; Jigsaw Toxic Comments \citep{jigsaw2017toxic}; EDOS \citep{kirk-etal-2023-semeval}; K-HATERS \citep{park-etal-2023-k}; Wikipedia Detox \citep{wulczyn2017ex}; K-MHaS \citep{lee-etal-2022-k}; RP-Mod \& RP-Crowd \citep{assenmacher2021rpmod}; FrenchToxicityPrompts \citep{brun-nikoulina-2024-frenchtoxicityprompts}; Unhealthy Comments Corpus \citep{price-etal-2020-six}; KOLD \citep{jeong-etal-2022-kold}; COLD \citep{deng-etal-2022-cold}; Al Jazeera comments \citep{mubarak-etal-2017-abusive}; CONDA \citep{weld-etal-2021-conda}; MetaHate \citep{piot2024metahate}; Slur Corpus \citep{kurrek-etal-2020-towards}; Olmo 3 web pages \citep{olmo2025olmo3}; Intervene in Hate Speech \citep{qian-etal-2019-benchmark}; CAD \citep{vidgen-etal-2021-introducing}; SBIC \citep{sap-etal-2020-social}; BAN-PL \citep{kolos-etal-2024-ban}; Russian Language Toxic Comments \citep{belchikov2019russian}; HateSpeechPL \citep{troszynski2017czy}; ToxiCN \citep{lu-etal-2023-facilitating}; C3 \citep{kolhatkar2023classifying}; Stanford Politeness \citep{danescu-niculescu-mizil-etal-2013-computational}; Stormfront \citep{de-gibert-etal-2018-hate}; YouTube Spam Collection \citep{alberto2015youtube,alberto2015tubespam}; Hate Speech Supersets \citep{tonneau-etal-2024-languages} \\
\addlinespace[1.5pt]
\dom{Microblogging \& social networking} & $35$ & $10.6$M & $17$ & Bluesky posts (used with permission); Bluesky \citep{failla2024im}; TGDataset \citep{lamorgia2025tgdataset}; Parler \citep{aliapoulios2021large}; L3Cube-HingCorpus \citep{nayak-joshi-2022-l3cube}; TwitterAAE \citep{blodgett-etal-2016-demographic}; Hate Speech Supersets \citep{tonneau-etal-2024-languages}; HateDay \citep{tonneau-etal-2025-hateday}; LCCC \citep{wang2020large}; Toxic Russian Comments (OK.ru) \citep{semiletov2020toxic}; EDOS \citep{kirk-etal-2023-semeval}; MetaHate \citep{piot2024metahate}; TweetEval \citep{barbieri-etal-2020-tweeteval}; Intervene in Hate Speech \citep{qian-etal-2019-benchmark}; MACD (Hindi) \citep{NEURIPS2022_a7c4163b}; Gab Hate Corpus \citep{kennedy2022introducing}; Hate Speech and Offensive Language \citep{davidson2017automated}; Multilingual Tweet Sentiment \citep{barbieri-etal-2022-xlm}; HateXplain \citep{mathew2020hatexplain}; TuPy-E \citep{oliveira2023tupye}; ToLD-Br \citep{leite-etal-2020-toxic}; SBIC \citep{sap-etal-2020-social}; Indonesian Hate Speech and Abusive Language \citep{ibrohim-budi-2019-multi}; PolEval 2019 \citep{ptaszynski2019results}; OSACT5 \citep{mubarak-etal-2022-overview}; GermEval 2018 \citep{wiegand2018overview}; HaSpeeDe 2 \citep{sanguinetti-etal-2020-haspeede}; OSACT4 \citep{mubarak-etal-2020-overview}; HateBR \citep{vargas-etal-2022-hatebr}; OLID \citep{zampieri-etal-2019-predicting}; MLMA \citep{ousidhoum-etal-2019-multilingual}; L-HSAB \citep{mulki-etal-2019-l}; OLID-BR \citep{trajano2023olidbr}; HASOC 2021 (Hindi) \citep{mandl2021overview}; HASOC 2019 (Hindi) \citep{mandl2019overview} \\
\addlinespace[1.5pt]
\dom{Goal-oriented dialogue} & $27$ & $3.5$M & $13$ & WildChat (public) \citep{zhao2024wildchat}; WildChat (full) \citep{zhao2024wildchat}; LMSYS-Chat-1M \citep{zheng2024lmsys}; compar:IA \citep{comparia2024conversations}; HH-RLHF \citep{bai2022training,ganguli2022red}; OpenAssistant 2 \citep{kopf2023openassistant}; Aya \citep{singh-etal-2024-aya}; Stack Exchange ($13$ sites, \citealp{stackexchange2024dump}); Arena 140k \citep{lmarena2025arena}; BeaverTails \citep{ji2023beavertails}; Aegis 2.0 \citep{ghosh-etal-2025-aegis2}; PolygloToxicityPrompts \citep{jain2024polyglotoxicityprompts}; Stanford Politeness \citep{danescu-niculescu-mizil-etal-2013-computational}; Aya Red-teaming \citep{aakanksha2024multilingual}; Olmo 3 web pages \citep{olmo2025olmo3} \\
\addlinespace[1.5pt]
\dom{Blogs \& reviews} & $8$ & $2.1$M & $15$ & Steam Reviews \citep{kieranpoc2023steam}; Olmo 3 web pages \citep{olmo2025olmo3}; BRAD \citep{elnagar2016brad}; HARD \citep{elnagar2018hotel}; NSMC \citep{park2015nsmc}; \v{C}SFD \citep{habernal-etal-2013-sentiment}; DBRD \citep{vanderburgh2019merits}; Mall.cz \citep{habernal-etal-2013-sentiment} \\
\addlinespace[1.5pt]
\dom{Entertainment \& media} & $9$ & $1.9$M & $16$ & OpenSubtitles \citep{lison-tiedemann-2016-opensubtitles2016}; SPoRC \citep{litterer-etal-2025-mapping}; LIGHT \citep{urbanek-etal-2019-learning}; Project Gutenberg \citep{projectgutenberg}; Reddit stories and jokes ($4$ subreddits, \citealp{heitmann2023arctic}); Olmo 3 web pages \citep{olmo2025olmo3} \\
\addlinespace[1.5pt]
\dom{Synthetic \& constructed} & $9$ & $1.3$M & $9$ & Bias templates \citep{dixon2018measuring}; ToxiGen \citep{hartvigsen-etal-2022-toxigen}; HolisticBias \citep{smith-etal-2022-im}; Bias templates (hi-Latn) \citep{jigsaw2021sentence}; Dynamically Generated Hate Speech \citep{vidgen-etal-2021-learning}; Bitext Customer Support \citep{bitext2023customer}; CONAN \citep{chung-etal-2019-conan}; GAHD \citep{goldzycher-etal-2024-improving}; Hate Speech Supersets \citep{tonneau-etal-2024-languages} \\
\addlinespace[1.5pt]
\dom{Professional \& institutional} & $9$ & $789$k & $11$ & ParlaMint-GB \citep{erjavec2023parlamint}; ParlaMint 5.0 \citep{erjavec2025parlamint,erjavec2023parlamint}; Linux Kernel Mailing List \citep{lkml2026archive}; VoxPopuli \citep{wang-etal-2021-voxpopuli}; Apache Jira \citep{apache2026jira}; Apache mailing lists \citep{apache2026mailing}; Enron \citep{klimt2004enron}; AMI \citep{carletta2006ami}; Clinton emails \citep{wikileaks2016clinton} \\
\addlinespace[1.5pt]
\dom{Informational \& news} & $5$ & $677$k & $17$ & Wikipedia \citep{wikimedia2026downloads}; Olmo 3 news pages \citep{olmo2025olmo3}; Olmo 3 informational pages \citep{olmo2025olmo3}; Project Gutenberg \citep{projectgutenberg}; HaSpeeDe 2 \citep{sanguinetti-etal-2020-haspeede} \\
\addlinespace[1.5pt]
\dom{Other} & $11$ & $3.6$M & $17$ & FineWeb2 \citep{penedo2025fineweb2}; Reddit (other subreddits) \citep{heitmann2023arctic}; PolygloToxicityPrompts \citep{jain2024polyglotoxicityprompts}; Wikisource \citep{wikisource2026}; Olmo 3 web pages \citep{olmo2025olmo3}; RealToxicityPrompts \citep{gehman2020realtoxicityprompts}; MetaHate \citep{piot2024metahate}; Measuring Hate Speech \citep{kennedy2020constructing}; IndicVoices \citep{javed-etal-2024-indicvoices}; EDOS \citep{kirk-etal-2023-semeval}; SMS Spam Collection \citep{almeida2011contributions} \\
\midrule
Total & $155$ & $39.8$M & $18$ & \\
\bottomrule
\end{tabular}
\caption{Training and evaluation data by domain, counted over train, validation, test and the held-out datasets. Langs.: languages with at least $1$\% of the domain's instances. Sources lists each domain's datasets in decreasing order of size; the parts of a dataset that spans several domains are listed in each of them. The full per-dataset list, with languages, sizes and references, is on the \href{https://huggingface.co/datasets/open-perspective/open-perspective-api-scores}{page of our composite dataset}.}
\label{tab:datasets}

%% file: custom.bib
@inproceedings{hartmann-etal-2026-bye,
    title = "Bye Bye Perspective {API}: Lessons for Building and Governing Measurement Infrastructure",
    author = "Hartmann, David  and
      Tonneau, Manuel  and
      Kraft, Angelie  and
      Seiling, LK  and
      Staufer, Dimitri  and
      Delobelle, Pieter  and
      Fillies, Jan  and
      Luther, Anna Ricarda  and
      Batzner, Jan  and
      Lisker, Mareike",
    editor = "Lee, Hung-Yi  and
      Dev, Sunipa  and
      Li, Jessy  and
      Elliott, Desmond",
    booktitle = "Findings of the {A}ssociation for {C}omputational {L}inguistics: {EMNLP} 2026",
    month = oct,
    year = "2026",
    address = "Budapest, Hungary",
    publisher = "Association for Computational Linguistics",
    url = "https://aclanthology.org/2026.findings-emnlp.2458/",
    doi = "10.18653/2026.findings-emnlp.2458",
    pages = "52890--52914",
    ISBN = "979-8-89176-462-0"
}

@inproceedings{guo2017calibration,
  title={On calibration of modern neural networks},
  author={Guo, Chuan and Pleiss, Geoff and Sun, Yu and Weinberger, Kilian Q},
  booktitle={International conference on machine learning},
  pages={1321--1330},
  year={2017},
  organization={PMLR}
}

@inproceedings{sap2019risk,
  title={The Risk of Racial Bias in Hate Speech Detection},
  author={Sap, Maarten and Card, Dallas and Gabriel, Saadia and Choi, Yejin and Smith, Noah A.},
  booktitle={Proceedings of the 57th Annual Meeting of the Association for Computational Linguistics},
  pages={1668--1678},
  year={2019},
  publisher={Association for Computational Linguistics},
  doi={10.18653/v1/P19-1163},
  url={https://aclanthology.org/P19-1163/}
}

@inproceedings{marone2025mmbert,
  title={mm{BERT}: A Modern Multilingual Encoder with Annealed Language Learning},
  author={Marone, Marc and Weller, Orion and Fleshman, William and Yang, Eugene and Lawrie, Dawn and Van Durme, Benjamin},
  booktitle={Proceedings of the 43rd International Conference on Machine Learning},
  series={Proceedings of Machine Learning Research},
  volume={306},
  pages={86768--86783},
  year={2026},
  url={https://proceedings.mlr.press/v306/marone26a.html}
}

@inproceedings{conneau2020unsupervised,
  title={Unsupervised Cross-lingual Representation Learning at Scale},
  author={Conneau, Alexis and Khandelwal, Kartikay and Goyal, Naman and Chaudhary, Vishrav and Wenzek, Guillaume and Guzm{\'a}n, Francisco and Grave, Edouard and Ott, Myle and Zettlemoyer, Luke and Stoyanov, Veselin},
  booktitle={Proceedings of the 58th Annual Meeting of the Association for Computational Linguistics},
  pages={8440--8451},
  year={2020},
  url={https://aclanthology.org/2020.acl-main.747/}
}

@article{hinton2015distilling,
  title={Distilling the Knowledge in a Neural Network},
  author={Hinton, Geoffrey and Vinyals, Oriol and Dean, Jeff},
  journal={arXiv preprint arXiv:1503.02531},
  year={2015}
}

@misc{Detoxify,
  title={Detoxify},
  author={Hanu, Laura and Thewlis, James and {Unitary team}},
  howpublished={Github. \url{https://github.com/unitaryai/detoxify}},
  year={2020}
}

@inproceedings{dementieva2025overview,
  title={Overview of the Multilingual Text Detoxification Task at {PAN} 2025},
  author={Dementieva, Daryna and Protasov, Vitaly and Babakov, Nikolay and Rizwan, Naquee and Alimova, Ilseyar and Brun, Caroline and Konovalov, Vasily and Muti, Arianna and Liebeskind, Chaya and Litvak, Marina and Nozza, Debora and Shah Khan, Shehryaar and Takeshita, Sotaro and Vanetik, Natalia and Ayele, Abinew Ali and Schneider, Florian and Wang, Xintong and Yimam, Seid Muhie and Elnagar, Ashraf and Mukherjee, Animesh and Panchenko, Alexander},
  booktitle={Working Notes of CLEF 2025 -- Conference and Labs of the Evaluation Forum},
  series={CEUR Workshop Proceedings},
  publisher={CEUR-WS.org},
  volume={4038},
  pages={3535--3567},
  year={2025},
  url={https://ceur-ws.org/Vol-4038/paper_278.pdf}
}

@inproceedings{lees2022new,
  title={A New Generation of {P}erspective {API}: Efficient Multilingual Character-level Transformers},
  author={Lees, Alyssa and Tran, Vinh Q. and Tay, Yi and Sorensen, Jeffrey and Gupta, Jai and Metzler, Donald and Vasserman, Lucy},
  booktitle={Proceedings of the 28th ACM SIGKDD Conference on Knowledge Discovery and Data Mining},
  pages={3197--3207},
  year={2022},
  publisher={ACM},
  doi={10.1145/3534678.3539147}
}

@inproceedings{gehman2020realtoxicityprompts,
  title={{R}eal{T}oxicity{P}rompts: Evaluating Neural Toxic Degeneration in Language Models},
  author={Gehman, Samuel and Gururangan, Suchin and Sap, Maarten and Choi, Yejin and Smith, Noah A.},
  booktitle={Findings of the Association for Computational Linguistics: EMNLP 2020},
  pages={3356--3369},
  year={2020},
  url={https://aclanthology.org/2020.findings-emnlp.301/}
}

@inproceedings{aakanksha2024multilingual,
  title={The Multilingual Alignment Prism: Aligning Global and Local Preferences to Reduce Harm},
  author={Aakanksha and Ahmadian, Arash and Ermis, Beyza and Goldfarb-Tarrant, Seraphina and Kreutzer, Julia and Fadaee, Marzieh and Hooker, Sara},
  booktitle={Proceedings of the 2024 Conference on Empirical Methods in Natural Language Processing},
  pages={12027--12049},
  year={2024},
  address={Miami, Florida, USA},
  publisher={Association for Computational Linguistics},
  doi={10.18653/v1/2024.emnlp-main.671},
  url={https://aclanthology.org/2024.emnlp-main.671/}
}

@inproceedings{alberto2015tubespam,
  title = {{TubeSpam}: Comment Spam Filtering on {YouTube}},
  author = {Alberto, Tulio C. and Lochter, Johannes V. and Almeida, Tiago A.},
  booktitle = {2015 IEEE 14th International Conference on Machine Learning and Applications (ICMLA)},
  pages = {138--143},
  year = {2015},
  publisher = {IEEE},
  doi = {10.1109/ICMLA.2015.37}
}

@misc{alberto2015youtube,
  title = {{YouTube} Spam Collection},
  author = {Alberto, T. C. and Lochter, J. V.},
  howpublished = {UCI Machine Learning Repository},
  doi = {10.24432/C58885},
  url = {https://archive.ics.uci.edu/dataset/380},
  year = {2015}
}

@article{aliapoulios2021large,
    title = "A Large Open Dataset from the {P}arler Social Network",
    author = "Aliapoulios, Max and Bevensee, Emmi and Blackburn, Jeremy and Bradlyn, Barry and De Cristofaro, Emiliano and Stringhini, Gianluca and Zannettou, Savvas",
    journal = "Proceedings of the International AAAI Conference on Web and Social Media",
    volume = "15",
    number = "1",
    pages = "943--951",
    year = "2021",
    doi = "10.1609/icwsm.v15i1.18117"
}

@inproceedings{almeida2011contributions,
  title = {Contributions to the study of {SMS} spam filtering: new collection and results},
  author = {Almeida, Tiago A. and Hidalgo, Jos{\'e} Mar{\'i}a G. and Yamakami, Akebo},
  booktitle = {Proceedings of the 11th ACM Symposium on Document Engineering},
  series = {DocEng '11},
  pages = {259--262},
  year = {2011},
  publisher = {ACM},
  address = {Mountain View, California, USA},
  doi = {10.1145/2034691.2034742}
}

@misc{apache2026jira,
  author = {{The Apache Software Foundation}},
  title = {{Apache JIRA} Issue Tracker (public issue comments)},
  howpublished = {\url{https://issues.apache.org/jira/}},
  year = {2026},
  note = {Accessed 2026}
}

@misc{apache2026mailing,
    title = "{Apache Software Foundation} Mailing List Archives",
    author = "{The Apache Software Foundation}",
    howpublished = "\url{https://lists.apache.org/}",
    year = "2026",
    note = "Public mailing list archives"
}

@misc{bai2022training,
  title = {Training a Helpful and Harmless Assistant with Reinforcement Learning from Human Feedback},
  author = {Yuntao Bai and Andy Jones and Kamal Ndousse and Amanda Askell and Anna Chen and Nova DasSarma and Dawn Drain and Stanislav Fort and Deep Ganguli and Tom Henighan and Nicholas Joseph and Saurav Kadavath and Jackson Kernion and Tom Conerly and Sheer El-Showk and Nelson Elhage and Zac Hatfield-Dodds and Danny Hernandez and Tristan Hume and Scott Johnston and Shauna Kravec and Liane Lovitt and Neel Nanda and Catherine Olsson and Dario Amodei and Tom Brown and Jack Clark and Sam McCandlish and Chris Olah and Ben Mann and Jared Kaplan},
  year = {2022},
  eprint = {2204.05862},
  archivePrefix = {arXiv},
  primaryClass = {cs.CL},
  url = {https://arxiv.org/abs/2204.05862}
}

@inproceedings{barbieri-etal-2020-tweeteval,
    title = "{T}weet{E}val: Unified Benchmark and Comparative Evaluation for Tweet Classification",
    author = "Barbieri, Francesco  and
      Camacho-Collados, Jose  and
      Espinosa Anke, Luis  and
      Neves, Leonardo",
    editor = "Cohn, Trevor  and
      He, Yulan  and
      Liu, Yang",
    booktitle = "Findings of the {A}ssociation for {C}omputational {L}inguistics: {EMNLP} 2020",
    month = nov,
    year = "2020",
    address = "Online",
    publisher = "Association for Computational Linguistics",
    url = "https://aclanthology.org/2020.findings-emnlp.148/",
    doi = "10.18653/v1/2020.findings-emnlp.148",
    pages = "1644--1650"
}

@inproceedings{barbieri-etal-2022-xlm,
    title = "{XLM}-{T}: Multilingual Language Models in {T}witter for Sentiment Analysis and Beyond",
    author = "Barbieri, Francesco  and
      Espinosa Anke, Luis  and
      Camacho-Collados, Jose",
    editor = "Calzolari, Nicoletta  and
      B{\'e}chet, Fr{\'e}d{\'e}ric  and
      Blache, Philippe  and
      Choukri, Khalid  and
      Cieri, Christopher  and
      Declerck, Thierry  and
      Goggi, Sara  and
      Isahara, Hitoshi  and
      Maegaard, Bente  and
      Mariani, Joseph  and
      Mazo, H{\'e}l{\`e}ne  and
      Odijk, Jan  and
      Piperidis, Stelios",
    booktitle = "Proceedings of the Thirteenth Language Resources and Evaluation Conference",
    month = jun,
    year = "2022",
    address = "Marseille, France",
    publisher = "European Language Resources Association",
    url = "https://aclanthology.org/2022.lrec-1.27/",
    pages = "258--266"
}

@misc{bitext2023customer,
  title = {Bitext - Customer Service Tagged Training Dataset for {LLM}-based Virtual Assistants},
  author = {{Bitext}},
  year = {2023},
  howpublished = {\url{https://huggingface.co/datasets/bitext/Bitext-customer-support-llm-chatbot-training-dataset}}
}

@inproceedings{borkan2019nuanced,
  title = {Nuanced Metrics for Measuring Unintended Bias with Real Data for Text Classification},
  author = {Borkan, Daniel and Dixon, Lucas and Sorensen, Jeffrey and Thain, Nithum and Vasserman, Lucy},
  booktitle = {Companion Proceedings of The 2019 World Wide Web Conference},
  series = {WWW '19},
  pages = {491--500},
  year = {2019},
  publisher = {ACM},
  doi = {10.1145/3308560.3317593}
}

@inproceedings{brun-nikoulina-2024-frenchtoxicityprompts,
    title = "{F}rench{T}oxicity{P}rompts: a Large Benchmark for Evaluating and Mitigating Toxicity in {F}rench Texts",
    author = "Brun, Caroline  and
      Nikoulina, Vassilina",
    editor = "Kumar, Ritesh  and
      Ojha, Atul Kr.  and
      Malmasi, Shervin  and
      Chakravarthi, Bharathi Raja  and
      Lahiri, Bornini  and
      Singh, Siddharth  and
      Ratan, Shyam",
    booktitle = "Proceedings of the Fourth Workshop on Threat, Aggression {\&} Cyberbullying @ {LREC}-{COLING}-2024",
    month = may,
    year = "2024",
    address = "Torino, Italia",
    publisher = "ELRA and ICCL",
    url = "https://aclanthology.org/2024.trac-1.12/",
    pages = "105--114"
}

@inproceedings{carletta2006ami,
  title = {The {AMI} Meeting Corpus: A Pre-announcement},
  author = {Carletta, Jean and Ashby, Simone and Bourban, Sebastien and Flynn, Mike and Guillemot, Mael and Hain, Thomas and Kadlec, Jaroslav and Karaiskos, Vasilis and Kraaij, Wessel and Kronenthal, Melissa and Lathoud, Guillaume and Lincoln, Mike and Lisowska, Agnes and McCowan, Iain and Post, Wilfried and Reidsma, Dennis and Wellner, Pierre},
  booktitle = {Machine Learning for Multimodal Interaction (MLMI 2005)},
  series = {Lecture Notes in Computer Science},
  volume = {3869},
  publisher = {Springer Berlin Heidelberg},
  pages = {28--39},
  year = {2006},
  doi = {10.1007/11677482_3}
}

@misc{chandrasekharan2019hybrid,
  title = {Hybrid Approaches to Detect Comments Violating Macro Norms on Reddit},
  author = {Chandrasekharan, Eshwar and Gilbert, Eric},
  year = {2019},
  eprint = {1904.03596},
  archivePrefix = {arXiv}
}

@inproceedings{chung-etal-2019-conan,
    title = "{CONAN} - {CO}unter {NA}rratives through Nichesourcing: a Multilingual Dataset of Responses to Fight Online Hate Speech",
    author = "Chung, Yi-Ling  and
      Kuzmenko, Elizaveta  and
      Tekiroglu, Serra Sinem  and
      Guerini, Marco",
    editor = "Korhonen, Anna  and
      Traum, David  and
      M{\`a}rquez, Llu{\'i}s",
    booktitle = "Proceedings of the 57th Annual Meeting of the {A}ssociation for {C}omputational {L}inguistics",
    month = jul,
    year = "2019",
    address = "Florence, Italy",
    publisher = "Association for Computational Linguistics",
    url = "https://aclanthology.org/P19-1271/",
    doi = "10.18653/v1/P19-1271",
    pages = "2819--2829"
}

@misc{comparia2024conversations,
  title = {compar:{IA} Conversations},
  author = {{Minist{\`e}re de la Culture}},
  howpublished = {\url{https://huggingface.co/datasets/ministere-culture/comparia-conversations}},
  note = {Etalab 2.0 licence},
  year = {2024}
}

@inproceedings{danescu-niculescu-mizil-etal-2013-computational,
    title = "A computational approach to politeness with application to social factors",
    author = "Danescu-Niculescu-Mizil, Cristian  and
      Sudhof, Moritz  and
      Jurafsky, Dan  and
      Leskovec, Jure  and
      Potts, Christopher",
    editor = "Schuetze, Hinrich  and
      Fung, Pascale  and
      Poesio, Massimo",
    booktitle = "Proceedings of the 51st Annual Meeting of the {A}ssociation for {C}omputational {L}inguistics (Volume 1: Long Papers)",
    month = aug,
    year = "2013",
    address = "Sofia, Bulgaria",
    publisher = "Association for Computational Linguistics",
    url = "https://aclanthology.org/P13-1025/",
    pages = "250--259"
}

@article{davidson2017automated,
  title={Automated Hate Speech Detection and the Problem of Offensive Language},
  author={Davidson, Thomas and Warmsley, Dana and Macy, Michael and Weber, Ingmar},
  journal={Proceedings of the International AAAI Conference on Web and Social Media},
  volume={11},
  number={1},
  pages={512--515},
  year={2017},
  doi={10.1609/icwsm.v11i1.14955}
}

@inproceedings{de-gibert-etal-2018-hate,
    title = "Hate Speech Dataset from a White Supremacy Forum",
    author = "de Gibert, Ona  and
      Perez, Naiara  and
      Garc{\'i}a-Pablos, Aitor  and
      Cuadros, Montse",
    editor = "Fi{\v{s}}er, Darja  and
      Huang, Ruihong  and
      Prabhakaran, Vinodkumar  and
      Voigt, Rob  and
      Waseem, Zeerak  and
      Wernimont, Jacqueline",
    booktitle = "Proceedings of the 2nd Workshop on Abusive Language Online ({ALW}2)",
    month = oct,
    year = "2018",
    address = "Brussels, Belgium",
    publisher = "Association for Computational Linguistics",
    url = "https://aclanthology.org/W18-5102/",
    doi = "10.18653/v1/W18-5102",
    pages = "11--20"
}

@inproceedings{deng-etal-2022-cold,
    title = "{COLD}: A Benchmark for {C}hinese Offensive Language Detection",
    author = "Deng, Jiawen  and
      Zhou, Jingyan  and
      Sun, Hao  and
      Zheng, Chujie  and
      Mi, Fei  and
      Meng, Helen  and
      Huang, Minlie",
    editor = "Goldberg, Yoav  and
      Kozareva, Zornitsa  and
      Zhang, Yue",
    booktitle = "Proceedings of the 2022 Conference on Empirical Methods in Natural Language Processing",
    month = dec,
    year = "2022",
    address = "Abu Dhabi, United Arab Emirates",
    publisher = "Association for Computational Linguistics",
    url = "https://aclanthology.org/2022.emnlp-main.796/",
    doi = "10.18653/v1/2022.emnlp-main.796",
    pages = "11580--11599"
}

@inproceedings{dixon2018measuring,
    title = "Measuring and Mitigating Unintended Bias in Text Classification",
    author = "Dixon, Lucas and Li, John and Sorensen, Jeffrey and Thain, Nithum and Vasserman, Lucy",
    booktitle = "Proceedings of the 2018 AAAI/ACM Conference on AI, Ethics, and Society",
    series = "AIES '18",
    pages = "67--73",
    year = "2018",
    publisher = "ACM",
    doi = "10.1145/3278721.3278729",
    url = "https://doi.org/10.1145/3278721.3278729"
}

@incollection{elnagar2018hotel,
  title = {Hotel Arabic-Reviews Dataset Construction for Sentiment Analysis Applications},
  author = {Elnagar, Ashraf and Khalifa, Yasmin S. and Einea, Anas},
  booktitle = {Intelligent Natural Language Processing: Trends and Applications},
  editor = {Shaalan, K. and Hassanien, A. and Tolba, F.},
  series = {Studies in Computational Intelligence},
  volume = {740},
  pages = {35--52},
  publisher = {Springer International Publishing},
  year = {2018},
  doi = {10.1007/978-3-319-67056-0_3}
}

@article{erjavec2023parlamint,
  title = {The ParlaMint corpora of parliamentary proceedings},
  author = {Erjavec, Toma{\v{z}} and Ogrodniczuk, Maciej and Osenova, Petya and Ljube{\v{s}}i{\'c}, Nikola and Simov, Kiril and Pan{\v{c}}ur, Andrej and Rudolf, Micha{\l} and Kopp, Maty{\'a}{\v{s}} and Barkarson, Starka{\dh}ur and Steingr{\'i}msson, Stein{\th}{\'o}r and {\c{C}}{\"o}ltekin, {\c{C}}a{\u{g}}r{\i} and de Does, Jesse and Depuydt, Katrien and Agnoloni, Tommaso and Venturi, Giulia and Calzada P{\'e}rez, Mar{\'i}a and de Macedo, Luciana D. and Navarretta, Costanza and Luxardo, Giancarlo and Coole, Matthew and Rayson, Paul and Morkevi{\v{c}}ius, Vaidas and Krilavi{\v{c}}ius, Tomas and Dar{\'g}is, Roberts and Ring, Orsolya and van Heusden, Ruben and Marx, Maarten and Fi{\v{s}}er, Darja},
  journal = {Language Resources and Evaluation},
  volume = {57},
  number = {1},
  pages = {415--448},
  year = {2023},
  publisher = {Springer},
  doi = {10.1007/s10579-021-09574-0}
}

@misc{erjavec2025parlamint,
  title = {Multilingual comparable corpora of parliamentary debates {ParlaMint} 5.0},
  author = {Erjavec, Toma{\v z} and Kopp, Maty{\'a}{\v s} and Kuzman Punger{\v s}ek, Taja and Ljube{\v s}i{\'c}, Nikola and Ogrodniczuk, Maciej and Osenova, Petya and others},
  howpublished = {Slovenian language resource repository {CLARIN}.{SI}},
  url = {http://hdl.handle.net/11356/2004},
  year = {2025}
}

@article{failla2024im,
  title = {``{I}'m in the {B}luesky Tonight'': Insights from a Year Worth of Social Data},
  author = {Failla, Andrea and Rossetti, Giulio},
  journal = {PLOS ONE},
  volume = {19},
  number = {11},
  pages = {e0310330},
  year = {2024},
  publisher = {Public Library of Science},
  doi = {10.1371/journal.pone.0310330}
}

@misc{ganguli2022red,
  title = {Red Teaming Language Models to Reduce Harms: Methods, Scaling Behaviors, and Lessons Learned},
  author = {Deep Ganguli and Liane Lovitt and Jackson Kernion and Amanda Askell and Yuntao Bai and Saurav Kadavath and Ben Mann and Ethan Perez and Nicholas Schiefer and Kamal Ndousse and Andy Jones and Sam Bowman and Anna Chen and Tom Conerly and Nova DasSarma and Dawn Drain and Nelson Elhage and Sheer El-Showk and Stanislav Fort and Zac Hatfield-Dodds and Tom Henighan and Danny Hernandez and Tristan Hume and Josh Jacobson and Scott Johnston and Shauna Kravec and Catherine Olsson and Sam Ringer and Eli Tran-Johnson and Dario Amodei and Tom Brown and Nicholas Joseph and Sam McCandlish and Chris Olah and Jared Kaplan and Jack Clark},
  year = {2022},
  eprint = {2209.07858},
  archivePrefix = {arXiv},
  primaryClass = {cs.CL},
  url = {https://arxiv.org/abs/2209.07858}
}

@inproceedings{ghosh-etal-2025-aegis2,
    title = "{AEGIS}2.0: A Diverse {AI} Safety Dataset and Risks Taxonomy for Alignment of {LLM} Guardrails",
    author = "Ghosh, Shaona  and
      Varshney, Prasoon  and
      Sreedhar, Makesh Narsimhan  and
      Padmakumar, Aishwarya  and
      Rebedea, Traian  and
      Varghese, Jibin Rajan  and
      Parisien, Christopher",
    editor = "Chiruzzo, Luis  and
      Ritter, Alan  and
      Wang, Lu",
    booktitle = "Proceedings of the 2025 Conference of the Nations of the {A}mericas Chapter of the {A}ssociation for {C}omputational {L}inguistics: Human Language Technologies (Volume 1: Long Papers)",
    month = apr,
    year = "2025",
    address = "Albuquerque, New Mexico",
    publisher = "Association for Computational Linguistics",
    url = "https://aclanthology.org/2025.naacl-long.306/",
    doi = "10.18653/v1/2025.naacl-long.306",
    pages = "5992--6026",
    ISBN = "979-8-89176-189-6"
}

@inproceedings{goldzycher-etal-2024-improving,
    title = "Improving Adversarial Data Collection by Supporting Annotators: Lessons from {GAHD}, a {G}erman Hate Speech Dataset",
    author = {Goldzycher, Janis  and
      R{\"o}ttger, Paul  and
      Schneider, Gerold},
    editor = "Duh, Kevin  and
      Gomez, Helena  and
      Bethard, Steven",
    booktitle = "Proceedings of the 2024 Conference of the {N}orth {A}merican Chapter of the {A}ssociation for {C}omputational {L}inguistics: Human Language Technologies (Volume 1: Long Papers)",
    month = jun,
    year = "2024",
    address = "Mexico City, Mexico",
    publisher = "Association for Computational Linguistics",
    url = "https://aclanthology.org/2024.naacl-long.248/",
    doi = "10.18653/v1/2024.naacl-long.248",
    pages = "4405--4424"
}

@misc{gusev2023pikabu,
  author = {Gusev, Ilya},
  title = {Pikabu dataset},
  howpublished = {\url{https://huggingface.co/datasets/IlyaGusev/pikabu}},
  year = {2023}
}

@inproceedings{habernal-etal-2013-sentiment,
    title = "Sentiment Analysis in {C}zech Social Media Using Supervised Machine Learning",
    author = "Habernal, Ivan  and
      Pt{\'a}{\v{c}}ek, Tom{\'a}{\v{s}}  and
      Steinberger, Josef",
    editor = "Balahur, Alexandra  and
      van der Goot, Erik  and
      Montoyo, Andres",
    booktitle = "Proceedings of the 4th Workshop on Computational Approaches to Subjectivity, Sentiment and Social Media Analysis",
    month = jun,
    year = "2013",
    address = "Atlanta, Georgia",
    publisher = "Association for Computational Linguistics",
    url = "https://aclanthology.org/W13-1609/",
    pages = "65--74"
}

@misc{heitmann2023arctic,
    title = "Arctic Shift: Making {R}eddit Data Accessible to Researchers, Moderators and Everyone Else",
    author = "Heitmann, Arthur",
    howpublished = "\url{https://github.com/ArthurHeitmann/arctic_shift}",
    year = "2023"
}

@inproceedings{hua-etal-2018-wikiconv,
    title = "{W}iki{C}onv: A Corpus of the Complete Conversational History of a Large Online Collaborative Community",
    author = "Hua, Yiqing  and
      Danescu-Niculescu-Mizil, Cristian  and
      Taraborelli, Dario  and
      Thain, Nithum  and
      Sorensen, Jeffery  and
      Dixon, Lucas",
    editor = "Riloff, Ellen  and
      Chiang, David  and
      Hockenmaier, Julia  and
      Tsujii, Jun{'}ichi",
    booktitle = "Proceedings of the 2018 Conference on Empirical Methods in Natural Language Processing",
    month = oct # "-" # nov,
    year = "2018",
    address = "Brussels, Belgium",
    publisher = "Association for Computational Linguistics",
    url = "https://aclanthology.org/D18-1305/",
    doi = "10.18653/v1/D18-1305",
    pages = "2818--2823"
}

@inproceedings{ibrohim-budi-2019-multi,
    title = "Multi-label Hate Speech and Abusive Language Detection in {I}ndonesian {T}witter",
    author = "Ibrohim, Muhammad Okky  and
      Budi, Indra",
    editor = "Roberts, Sarah T.  and
      Tetreault, Joel  and
      Prabhakaran, Vinodkumar  and
      Waseem, Zeerak",
    booktitle = "Proceedings of the Third Workshop on Abusive Language Online",
    month = aug,
    year = "2019",
    address = "Florence, Italy",
    publisher = "Association for Computational Linguistics",
    url = "https://aclanthology.org/W19-3506/",
    doi = "10.18653/v1/W19-3506",
    pages = "46--57"
}

@inproceedings{inaba2019open2ch,
  title={An Example-Based Dialogue System Using the Open2ch Dialogue Corpus (in {J}apanese)},
  author={Inaba, Michimasa},
  booktitle={The 87th Meeting of the {JSAI} Special Interest Group on Spoken Language Understanding and Dialogue Processing (SIG-SLUD-B902-33)},
  pages={129--132},
  year={2019},
  url={https://github.com/1never/open2ch-dialogue-corpus}
}

@inproceedings{jain2024polyglotoxicityprompts,
  title={PolygloToxicityPrompts: Multilingual Evaluation of Neural Toxic Degeneration in Large Language Models},
  author={Jain, Devansh and Kumar, Priyanshu and Gehman, Samuel and Zhou, Xuhui and Hartvigsen, Thomas and Sap, Maarten},
  booktitle={First Conference on Language Modeling},
  year={2024},
  url={https://arxiv.org/abs/2405.09373}
}

@inproceedings{ji2023beavertails,
 author = {Ji, Jiaming and Liu, Mickel and Dai, Josef and Pan, Xuehai and Zhang, Chi and Bian, Ce and Chen, Boyuan and Sun, Ruiyang and Wang, Yizhou and Yang, Yaodong},
 booktitle = {Advances in Neural Information Processing Systems},
 doi = {10.52202/075280-1072},
 editor = {A. Oh and T. Naumann and A. Globerson and K. Saenko and M. Hardt and S. Levine},
 pages = {24678--24704},
 publisher = {Curran Associates, Inc.},
 title = {BeaverTails: Towards Improved Safety Alignment of LLM via a Human-Preference Dataset},
 url = {https://proceedings.neurips.cc/paper_files/paper/2023/file/4dbb61cb68671edc4ca3712d70083b9f-Paper-Datasets_and_Benchmarks.pdf},
 volume = {36},
 year = {2023}
}

@misc{jigsaw2021sentence,
  author = {{Jigsaw / Conversation AI}},
  title = {Unintended ML Bias Analysis: Sentence Templates (hi-Latn)},
  howpublished = {\url{https://github.com/conversationai/unintended-ml-bias-analysis/tree/main/sentence_templates}},
  year = {2021}
}

@article{kennedy2020constructing,
  title={Constructing interval variables via faceted Rasch measurement and multitask deep learning: a hate speech application},
  author={Kennedy, Chris J and Bacon, Geoff and Sahn, Alexander and von Vacano, Claudia},
  journal={arXiv preprint arXiv:2009.10277},
  year={2020}
}

@article{kennedy2022introducing,
  title = {Introducing the Gab Hate Corpus: defining and applying hate-based rhetoric to social media posts at scale},
  author = {Kennedy, Brendan and Atari, Mohammad and Davani, Aida Mostafazadeh and Yeh, Leigh and Omrani, Ali and Kim, Yehsong and Coombs, Kris and Havaldar, Shreya and Portillo-Wightman, Gwenyth and Gonzalez, Elaine and Hoover, Joe and Azatian, Aida and Hussain, Alyzeh and Lara, Austin and Cardenas, Gabriel and Omary, Adam and Park, Christina and Wang, Xin and Wijaya, Clarisa and Zhang, Yong and Meyerowitz, Beth and Dehghani, Morteza},
  journal = {Language Resources and Evaluation},
  volume = {56},
  number = {1},
  pages = {79--108},
  year = {2022},
  publisher = {Springer},
  doi = {10.1007/s10579-021-09569-x}
}

@misc{kieranpoc2023steam,
  title = {100 Million+ {S}team Reviews},
  author = {{KieranPO'C}},
  howpublished = {\url{https://www.kaggle.com/datasets/kieranpoc/steam-reviews}},
  year = {2023}
}

@inproceedings{kirk-etal-2023-semeval,
    title = "{S}em{E}val-2023 Task 10: Explainable Detection of Online Sexism",
    author = {Kirk, Hannah  and
      Yin, Wenjie  and
      Vidgen, Bertie  and
      R{\"o}ttger, Paul},
    editor = {Ojha, Atul Kr.  and
      Do{\u{g}}ru{\"o}z, A. Seza  and
      Da San Martino, Giovanni  and
      Tayyar Madabushi, Harish  and
      Kumar, Ritesh  and
      Sartori, Elisa},
    booktitle = "Proceedings of the 17th {I}nternational {W}orkshop on {S}emantic {E}valuation ({S}em{E}val-2023)",
    month = jul,
    year = "2023",
    address = "Toronto, Canada",
    publisher = "Association for Computational Linguistics",
    url = "https://aclanthology.org/2023.semeval-1.305/",
    doi = "10.18653/v1/2023.semeval-1.305",
    pages = "2193--2210"
}

@inproceedings{klimt2004enron,
    title = "The {E}nron Corpus: A New Dataset for Email Classification Research",
    author = "Klimt, Bryan and Yang, Yiming",
    booktitle = "Machine Learning: ECML 2004",
    series = "Lecture Notes in Computer Science",
    pages = "217--226",
    year = "2004",
    publisher = "Springer Berlin Heidelberg",
    doi = "10.1007/978-3-540-30115-8_22"
}

@article{kolhatkar2019sfu,
  title = {The {SFU} Opinion and Comments Corpus: A Corpus for the Analysis of Online News Comments},
  author = {Kolhatkar, Varada and Wu, Hanhan and Cavasso, Luca and Francis, Emilie and Shukla, Kavan and Taboada, Maite},
  journal = {Corpus Pragmatics},
  volume = {4},
  number = {2},
  pages = {155--190},
  year = {2019},
  publisher = {Springer},
  doi = {10.1007/s41701-019-00065-w}
}

@article{kolhatkar2023classifying,
  title = {Classifying constructive comments},
  author = {Kolhatkar, Varada and Thain, Nithum and Sorensen, Jeffrey and Dixon, Lucas and Taboada, Maite},
  journal = {First Monday},
  year = {2023},
  month = apr,
  doi = {10.5210/fm.v28i4.13163},
  publisher = {University of Illinois Libraries}
}

@inproceedings{kolos-etal-2024-ban,
    title = "{BAN}-{PL}: A {P}olish Dataset of Banned Harmful and Offensive Content from Wykop.pl Web Service",
    author = "Kolos, Anna  and
      Okulska, Inez  and
      G{\l}{\k{a}}bi{\'n}ska, Kinga  and
      Karlinska, Agnieszka  and
      Wisnios, Emilia  and
      Ellerik, Pawe{\l}  and
      Pra{\l}at, Andrzej",
    editor = "Calzolari, Nicoletta  and
      Kan, Min-Yen  and
      Hoste, Veronique  and
      Lenci, Alessandro  and
      Sakti, Sakriani  and
      Xue, Nianwen",
    booktitle = "Proceedings of the 2024 Joint International Conference on Computational Linguistics, Language Resources and Evaluation ({LREC}-{COLING} 2024)",
    month = may,
    year = "2024",
    address = "Torino, Italia",
    publisher = "ELRA and ICCL",
    url = "https://aclanthology.org/2024.lrec-main.190/",
    pages = "2107--2118"
}

@inproceedings{kopf2023openassistant,
  title={OpenAssistant Conversations -- Democratizing Large Language Model Alignment},
  author={K{\"o}pf, Andreas and Kilcher, Yannic and von R{\"u}tte, Dimitri and Anagnostidis, Sotiris and Tam, Zhi-Rui and Stevens, Keith and Barhoum, Abdullah and Duc, Nguyen Minh and Stanley, Oliver and Nagyfi, Rich{\'a}rd and ES, Shahul and Suri, Sameer and Glushkov, David and Dantuluri, Arnav and Maguire, Andrew and Schuhmann, Christoph and Nguyen, Huu and Mattick, Alexander},
  booktitle={Advances in Neural Information Processing Systems 36 (Datasets and Benchmarks Track)},
  volume={36},
  year={2023},
  url={https://proceedings.neurips.cc/paper_files/paper/2023/hash/949f0f8f32267d297c2d4e3ee10a2e7e-Abstract-Datasets_and_Benchmarks.html}
}

@inproceedings{kurrek-etal-2020-towards,
    title = "Towards a Comprehensive Taxonomy and Large-Scale Annotated Corpus for Online Slur Usage",
    author = "Kurrek, Jana  and
      Saleem, Haji Mohammad  and
      Ruths, Derek",
    editor = "Akiwowo, Seyi  and
      Vidgen, Bertie  and
      Prabhakaran, Vinodkumar  and
      Waseem, Zeerak",
    booktitle = "Proceedings of the Fourth Workshop on Online Abuse and Harms",
    month = nov,
    year = "2020",
    address = "Online",
    publisher = "Association for Computational Linguistics",
    url = "https://aclanthology.org/2020.alw-1.17/",
    doi = "10.18653/v1/2020.alw-1.17",
    pages = "138--149"
}

@inproceedings{lamorgia2025tgdataset,
    title = "{TGD}ataset: Collecting and Exploring the Largest {T}elegram Channels Dataset",
    author = "La Morgia, Massimo and Mei, Alessandro and Mongardini, Alberto Maria",
    booktitle = "Proceedings of the 31st ACM SIGKDD Conference on Knowledge Discovery and Data Mining V.1",
    series = "KDD '25",
    pages = "2325--2334",
    year = "2025",
    publisher = "ACM",
    doi = "10.1145/3690624.3709397"
}

@inproceedings{leite-etal-2020-toxic,
    title = "Toxic Language Detection in Social Media for {B}razilian {P}ortuguese: New Dataset and Multilingual Analysis",
    author = "Leite, Jo{\~a}o Augusto  and
      Silva, Diego  and
      Bontcheva, Kalina  and
      Scarton, Carolina",
    editor = "Wong, Kam-Fai  and
      Knight, Kevin  and
      Wu, Hua",
    booktitle = "Proceedings of the 1st Conference of the {A}sia-Pacific Chapter of the {A}ssociation for {C}omputational {L}inguistics and the 10th International Joint Conference on Natural Language Processing",
    month = dec,
    year = "2020",
    address = "Suzhou, China",
    publisher = "Association for Computational Linguistics",
    url = "https://aclanthology.org/2020.aacl-main.91/",
    doi = "10.18653/v1/2020.aacl-main.91",
    pages = "914--924"
}

@inproceedings{lison-tiedemann-2016-opensubtitles2016,
    title = "{O}pen{S}ubtitles2016: Extracting Large Parallel Corpora from Movie and {TV} Subtitles",
    author = {Lison, Pierre  and
      Tiedemann, J{\"o}rg},
    editor = "Calzolari, Nicoletta  and
      Choukri, Khalid  and
      Declerck, Thierry  and
      Goggi, Sara  and
      Grobelnik, Marko  and
      Maegaard, Bente  and
      Mariani, Joseph  and
      Mazo, Helene  and
      Moreno, Asuncion  and
      Odijk, Jan  and
      Piperidis, Stelios",
    booktitle = "Proceedings of the Tenth International Conference on Language Resources and Evaluation ({LREC}'16)",
    month = may,
    year = "2016",
    address = "Portoro{\v{z}}, Slovenia",
    publisher = "European Language Resources Association (ELRA)",
    url = "https://aclanthology.org/L16-1147/",
    pages = "923--929"
}

@inproceedings{litterer-etal-2025-mapping,
    title = "Mapping the Podcast Ecosystem with the Structured Podcast Research Corpus",
    author = "Litterer, Benjamin Roger  and
      Jurgens, David  and
      Card, Dallas",
    editor = "Che, Wanxiang  and
      Nabende, Joyce  and
      Shutova, Ekaterina  and
      Pilehvar, Mohammad Taher",
    booktitle = "Proceedings of the 63rd Annual Meeting of the {A}ssociation for {C}omputational {L}inguistics (Volume 1: Long Papers)",
    month = jul,
    year = "2025",
    address = "Vienna, Austria",
    publisher = "Association for Computational Linguistics",
    url = "https://aclanthology.org/2025.acl-long.1222/",
    doi = "10.18653/v1/2025.acl-long.1222",
    pages = "25132--25154",
    ISBN = "979-8-89176-251-0"
}

@misc{lkml2026archive,
  title = {Linux Kernel Mailing List Archive},
  author = {{The Linux Kernel Organization}},
  howpublished = {\url{https://lore.kernel.org/lkml/}},
  note = {Accessed 2026},
  year = {2026}
}

@misc{lmarena2025arena,
  title = {Arena Human Preference 140k},
  author = {{LMArena}},
  year = {2025},
  howpublished = {\url{https://huggingface.co/datasets/lmarena-ai/arena-human-preference-140k}}
}

@inproceedings{lu-etal-2023-facilitating,
    title = "Facilitating Fine-grained Detection of {C}hinese Toxic Language: Hierarchical Taxonomy, Resources, and Benchmarks",
    author = "Lu, Junyu  and
      Xu, Bo  and
      Zhang, Xiaokun  and
      Min, Changrong  and
      Yang, Liang  and
      Lin, Hongfei",
    editor = "Rogers, Anna  and
      Boyd-Graber, Jordan  and
      Okazaki, Naoaki",
    booktitle = "Proceedings of the 61st Annual Meeting of the {A}ssociation for {C}omputational {L}inguistics (Volume 1: Long Papers)",
    month = jul,
    year = "2023",
    address = "Toronto, Canada",
    publisher = "Association for Computational Linguistics",
    url = "https://aclanthology.org/2023.acl-long.898/",
    doi = "10.18653/v1/2023.acl-long.898",
    pages = "16235--16250"
}

@inproceedings{mandl2019overview,
    title = "Overview of the {HASOC} Track at {FIRE} 2019: Hate Speech and Offensive Content Identification in {I}ndo-{E}uropean Languages",
    author = "Mandl, Thomas and Modha, Sandip and Majumder, Prasenjit and Patel, Daksh and Dave, Mohana and Mandlia, Chintak and Patel, Aditya",
    booktitle = "Proceedings of the 11th Forum for Information Retrieval Evaluation",
    series = "FIRE '19",
    pages = "14--17",
    year = "2019",
    publisher = "ACM",
    doi = "10.1145/3368567.3368584"
}

@inproceedings{mandl2021overview,
  title={Overview of the {HASOC} Subtrack at {FIRE} 2021: Hate Speech and Offensive Content Identification in {E}nglish and {I}ndo-{A}ryan Languages},
  author={Mandl, Thomas and Modha, Sandip and Shahi, Gautam Kishore and Madhu, Hiren and Satapara, Shrey and Majumder, Prasenjit and Sch{\"a}fer, Johannes and Ranasinghe, Tharindu and Zampieri, Marcos and Nandini, Durgesh and Jaiswal, Amit Kumar},
  booktitle={Working Notes of FIRE 2021 -- Forum for Information Retrieval Evaluation},
  series={CEUR Workshop Proceedings},
  volume={3159},
  pages={1--19},
  year={2021},
  url={https://ceur-ws.org/Vol-3159/T1-1.pdf}
}

@inproceedings{mathew2020hatexplain,
  title={{HateXplain}: A Benchmark Dataset for Explainable Hate Speech Detection},
  author={Mathew, Binny and Saha, Punyajoy and Yimam, Seid Muhie and Biemann, Chris and Goyal, Pawan and Mukherjee, Animesh},
  booktitle={Proceedings of the AAAI Conference on Artificial Intelligence},
  volume={35},
  number={17},
  pages={14867--14875},
  year={2021},
  doi={10.1609/aaai.v35i17.17745}
}

@inproceedings{moon-etal-2020-beep,
    title = "{BEEP}! {K}orean Corpus of Online News Comments for Toxic Speech Detection",
    author = "Moon, Jihyung  and
      Cho, Won Ik  and
      Lee, Junbum",
    editor = "Ku, Lun-Wei  and
      Li, Cheng-Te",
    booktitle = "Proceedings of the Eighth International Workshop on Natural Language Processing for Social Media",
    month = jul,
    year = "2020",
    address = "Online",
    publisher = "Association for Computational Linguistics",
    url = "https://aclanthology.org/2020.socialnlp-1.4/",
    doi = "10.18653/v1/2020.socialnlp-1.4",
    pages = "25--31"
}

@inproceedings{mubarak-etal-2017-abusive,
    title = "Abusive Language Detection on {A}rabic Social Media",
    author = "Mubarak, Hamdy  and
      Darwish, Kareem  and
      Magdy, Walid",
    editor = "Waseem, Zeerak  and
      Chung, Wendy Hui Kyong  and
      Hovy, Dirk  and
      Tetreault, Joel",
    booktitle = "Proceedings of the First Workshop on Abusive Language Online",
    month = aug,
    year = "2017",
    address = "Vancouver, BC, Canada",
    publisher = "Association for Computational Linguistics",
    url = "https://aclanthology.org/W17-3008/",
    doi = "10.18653/v1/W17-3008",
    pages = "52--56"
}

@inproceedings{mubarak-etal-2022-overview,
    title = "Overview of {OSACT}5 Shared Task on {A}rabic Offensive Language and Hate Speech Detection",
    author = "Mubarak, Hamdy  and
      Al-Khalifa, Hend  and
      Al-Thubaity, Abdulmohsen",
    editor = "Al-Khalifa, Hend  and
      Elsayed, Tamer  and
      Mubarak, Hamdy  and
      Al-Thubaity, Abdulmohsen  and
      Magdy, Walid  and
      Darwish, Kareem",
    booktitle = "Proceedings of the 5th Workshop on Open-Source {A}rabic Corpora and Processing Tools with Shared Tasks on Qur'an {QA} and Fine-Grained Hate Speech Detection",
    month = jun,
    year = "2022",
    address = "Marseille, France",
    publisher = "European Language Resources Association",
    url = "https://aclanthology.org/2022.osact-1.20/",
    pages = "162--166"
}

@inproceedings{nayak-joshi-2022-l3cube,
    title = "{L}3{C}ube-{H}ing{C}orpus and {H}ing{BERT}: A Code Mixed {H}indi-{E}nglish Dataset and {BERT} Language Models",
    author = "Nayak, Ravindra  and
      Joshi, Raviraj",
    editor = "Jha, Girish Nath  and
      L., Sobha  and
      Bali, Kalika  and
      Ojha, Atul Kr.",
    booktitle = "Proceedings of the {WILDRE}-6 Workshop within the 13th Language Resources and Evaluation Conference",
    month = jun,
    year = "2022",
    address = "Marseille, France",
    publisher = "European Language Resources Association",
    url = "https://aclanthology.org/2022.wildre-1.2/",
    pages = "7--12"
}

@misc{oliveira2023tupye,
      title={TuPy-E: detecting hate speech in Brazilian Portuguese social media with a novel dataset and comprehensive analysis of models}, 
      author={Felipe Oliveira and Victoria Reis and Nelson Ebecken},
      year={2023},
      eprint={2312.17704},
      archivePrefix={arXiv},
      primaryClass={cs.CL},
      url={https://arxiv.org/abs/2312.17704}, 
}

@misc{olmo2025olmo3,
      title={Olmo 3}, 
      author={Team Olmo and Allyson Ettinger and Amanda Bertsch and Bailey Kuehl and David Graham and David Heineman and Dirk Groeneveld and Faeze Brahman and Finbarr Timbers and Hamish Ivison and Jacob Morrison and Jake Poznanski and Kyle Lo and Luca Soldaini and Matt Jordan and Mayee Chen and Michael Noukhovitch and Nathan Lambert and Pete Walsh and Pradeep Dasigi and Robert Berry and Saumya Malik and Saurabh Shah and Scott Geng and Shane Arora and Shashank Gupta and Taira Anderson and Teng Xiao and Tyler Murray and Tyler Romero and Victoria Graf and Akari Asai and Akshita Bhagia and Alexander Wettig and Alisa Liu and Aman Rangapur and Chloe Anastasiades and Costa Huang and Dustin Schwenk and Harsh Trivedi and Ian Magnusson and Jaron Lochner and Jiacheng Liu and Lester James V. Miranda and Maarten Sap and Malia Morgan and Michael Schmitz and Michal Guerquin and Michael Wilson and Regan Huff and Ronan Le Bras and Rui Xin and Rulin Shao and Sam Skjonsberg and Shannon Zejiang Shen and Shuyue Stella Li and Tucker Wilde and Valentina Pyatkin and Will Merrill and Yapei Chang and Yuling Gu and Zhiyuan Zeng and Ashish Sabharwal and Luke Zettlemoyer and Pang Wei Koh and Ali Farhadi and Noah A. Smith and Hannaneh Hajishirzi},
      year={2025},
      eprint={2512.13961},
      archivePrefix={arXiv},
      primaryClass={cs.CL},
      url={https://arxiv.org/abs/2512.13961}, 
}

@misc{openindex2026hackernews,
  title = {Hacker News -- Complete Archive},
  author = {{OpenIndex}},
  howpublished = {\url{https://huggingface.co/datasets/open-index/hacker-news}},
  note = {ODC-BY 1.0; content from Hacker News (Y Combinator)},
  year = {2026}
}

@inproceedings{ousidhoum-etal-2019-multilingual,
    title = "Multilingual and Multi-Aspect Hate Speech Analysis",
    author = "Ousidhoum, Nedjma  and
      Lin, Zizheng  and
      Zhang, Hongming  and
      Song, Yangqiu  and
      Yeung, Dit-Yan",
    editor = "Inui, Kentaro  and
      Jiang, Jing  and
      Ng, Vincent  and
      Wan, Xiaojun",
    booktitle = "Proceedings of the 2019 Conference on Empirical Methods in Natural Language Processing and the 9th International Joint Conference on Natural Language Processing ({EMNLP}-{IJCNLP})",
    month = nov,
    year = "2019",
    address = "Hong Kong, China",
    publisher = "Association for Computational Linguistics",
    url = "https://aclanthology.org/D19-1474/",
    doi = "10.18653/v1/D19-1474",
    pages = "4675--4684"
}

@article{papasavva2020raiders,
    title = "Raiders of the Lost Kek: 3.5 Years of Augmented 4chan Posts from the Politically Incorrect Board",
    author = "Papasavva, Antonis and Zannettou, Savvas and De Cristofaro, Emiliano and Stringhini, Gianluca and Blackburn, Jeremy",
    journal = "Proceedings of the International AAAI Conference on Web and Social Media",
    volume = "14",
    number = "1",
    pages = "885--894",
    year = "2020",
    doi = "10.1609/icwsm.v14i1.7354"
}

@inproceedings{park-etal-2023-k,
    title = "K-{HATERS}: A Hate Speech Detection Corpus in {K}orean with Target-Specific Ratings",
    author = "Park, Chaewon  and
      Kim, Soohwan  and
      Park, Kyubyong  and
      Park, Kunwoo",
    editor = "Bouamor, Houda  and
      Pino, Juan  and
      Bali, Kalika",
    booktitle = "Findings of the {A}ssociation for {C}omputational {L}inguistics: {EMNLP} 2023",
    month = dec,
    year = "2023",
    address = "Singapore",
    publisher = "Association for Computational Linguistics",
    url = "https://aclanthology.org/2023.findings-emnlp.952/",
    doi = "10.18653/v1/2023.findings-emnlp.952",
    pages = "14264--14278"
}

@misc{park2015nsmc,
    title = "{N}aver Sentiment Movie Corpus v1.0",
    author = "Park, Lucy",
    howpublished = "\url{https://github.com/e9t/nsmc}",
    year = "2015"
}

@inproceedings{penedo2025fineweb2,
  title={{FineWeb2}: One Pipeline to Scale Them All -- Adapting Pre-Training Data Processing to Every Language},
  author={Penedo, Guilherme and Kydl{\'i}{\v{c}}ek, Hynek and Sabol{\v{c}}ec, Vinko and Messmer, Bettina and Foroutan, Negar and Kargaran, Amir Hossein and Raffel, Colin and Jaggi, Martin and Von Werra, Leandro and Wolf, Thomas},
  booktitle={Second Conference on Language Modeling},
  year={2025},
  url={https://openreview.net/forum?id=jnRBe6zatP}
}

@article{piot2024metahate,
  title = {{MetaHate}: A Dataset for Unifying Efforts on Hate Speech Detection},
  author = {Piot, Paloma and Mart{\'i}n-Rodilla, Patricia and Parapar, Javier},
  journal = {Proceedings of the International AAAI Conference on Web and Social Media},
  volume = {18},
  pages = {2025--2039},
  year = {2024},
  publisher = {AAAI},
  doi = {10.1609/icwsm.v18i1.31445}
}

@inproceedings{price-etal-2020-six,
    title = "Six Attributes of Unhealthy Conversations",
    author = "Price, Ilan  and
      Gifford-Moore, Jordan  and
      Flemming, Jory  and
      Musker, Saul  and
      Roichman, Maayan  and
      Sylvain, Guillaume  and
      Thain, Nithum  and
      Dixon, Lucas  and
      Sorensen, Jeffrey",
    editor = "Akiwowo, Seyi  and
      Vidgen, Bertie  and
      Prabhakaran, Vinodkumar  and
      Waseem, Zeerak",
    booktitle = "Proceedings of the Fourth Workshop on Online Abuse and Harms",
    month = nov,
    year = "2020",
    address = "Online",
    publisher = "Association for Computational Linguistics",
    url = "https://aclanthology.org/2020.alw-1.15/",
    doi = "10.18653/v1/2020.alw-1.15",
    pages = "114--124"
}

@misc{projectgutenberg,
  title = {Project Gutenberg},
  author = {{Project Gutenberg}},
  year = {2026},
  howpublished = {\url{https://www.gutenberg.org}},
  note = {Accessed 2026}
}

@inproceedings{qian-etal-2019-benchmark,
    title = "A Benchmark Dataset for Learning to Intervene in Online Hate Speech",
    author = "Qian, Jing  and
      Bethke, Anna  and
      Liu, Yinyin  and
      Belding, Elizabeth  and
      Wang, William Yang",
    editor = "Inui, Kentaro  and
      Jiang, Jing  and
      Ng, Vincent  and
      Wan, Xiaojun",
    booktitle = "Proceedings of the 2019 Conference on Empirical Methods in Natural Language Processing and the 9th International Joint Conference on Natural Language Processing ({EMNLP}-{IJCNLP})",
    month = nov,
    year = "2019",
    address = "Hong Kong, China",
    publisher = "Association for Computational Linguistics",
    url = "https://aclanthology.org/D19-1482/",
    doi = "10.18653/v1/D19-1482",
    pages = "4755--4764"
}

@inproceedings{sanguinetti-etal-2020-haspeede,
    title = "{H}a{S}pee{D}e 2 @ {EVALITA}2020: Overview of the {EVALITA} 2020 Hate Speech Detection Task",
    author = "Sanguinetti, Manuela  and
      Comandini, Gloria  and
      Di Nuovo, Elisa  and
      Frenda, Simona  and
      Stranisci, Marco  and
      Bosco, Cristina  and
      Caselli, Tommaso  and
      Patti, Viviana  and
      Russo, Irene",
    editor = "Basile, Valerio  and
      Croce, Danilo  and
      Di Maro, Maria  and
      Passaro, Lucia C.",
    booktitle = "Proceedings of the Seventh Evaluation Campaign of Natural Language Processing and Speech Tools for {I}talian. Final Workshop ({EVALITA} 2020)",
    month = dec,
    year = "2020",
    address = "Online",
    publisher = "CEUR Workshop Proceedings",
    url = "https://aclanthology.org/2020.evalita-1.15/",
    pages = "78--86",
    ISBN = "979-12-80136-27-5"
}

@inproceedings{sap-etal-2020-social,
    title = "Social Bias Frames: Reasoning about Social and Power Implications of Language",
    author = "Sap, Maarten  and
      Gabriel, Saadia  and
      Qin, Lianhui  and
      Jurafsky, Dan  and
      Smith, Noah A.  and
      Choi, Yejin",
    editor = "Jurafsky, Dan  and
      Chai, Joyce  and
      Schluter, Natalie  and
      Tetreault, Joel",
    booktitle = "Proceedings of the 58th Annual Meeting of the {A}ssociation for {C}omputational {L}inguistics",
    month = jul,
    year = "2020",
    address = "Online",
    publisher = "Association for Computational Linguistics",
    url = "https://aclanthology.org/2020.acl-main.486/",
    doi = "10.18653/v1/2020.acl-main.486",
    pages = "5477--5490"
}

@inproceedings{schabus2017one,
  title = {One Million Posts: A Data Set of {G}erman Online Discussions},
  author = {Schabus, Dietmar and Skowron, Marcin and Trapp, Martin},
  booktitle = {Proceedings of the 40th International ACM SIGIR Conference on Research and Development in Information Retrieval},
  series = {SIGIR '17},
  pages = {1241--1244},
  year = {2017},
  publisher = {ACM},
  doi = {10.1145/3077136.3080711}
}

@misc{semiletov2020toxic,
  author = {Semiletov, Alexander},
  title = {Toxic Russian Comments: Labelled comments from the popular Russian social network},
  howpublished = {\url{https://www.kaggle.com/datasets/alexandersemiletov/toxic-russian-comments}},
  year = {2020}
}

@inproceedings{singh-etal-2024-aya,
    title = "{A}ya Dataset: An Open-Access Collection for Multilingual Instruction Tuning",
    author = {Singh, Shivalika  and
      Vargus, Freddie  and
      D{'}souza, Daniel  and
      Karlsson, B{\"o}rje F.  and
      Mahendiran, Abinaya  and
      Ko, Wei-Yin  and
      Shandilya, Herumb  and
      Patel, Jay  and
      Mataciunas, Deividas  and
      O{'}Mahony, Laura  and
      Zhang, Mike  and
      Hettiarachchi, Ramith  and
      Wilson, Joseph  and
      Machado, Marina  and
      Moura, Luisa  and
      Krzemi{\'n}ski, Dominik  and
      Fadaei, Hakimeh  and
      Ergun, Irem  and
      Okoh, Ifeoma  and
      Alaagib, Aisha  and
      Mudannayake, Oshan  and
      Alyafeai, Zaid  and
      Chien, Vu  and
      Ruder, Sebastian  and
      Guthikonda, Surya  and
      Alghamdi, Emad  and
      Gehrmann, Sebastian  and
      Muennighoff, Niklas  and
      Bartolo, Max  and
      Kreutzer, Julia  and
      {\"U}st{\"u}n, Ahmet  and
      Fadaee, Marzieh  and
      Hooker, Sara},
    editor = "Ku, Lun-Wei  and
      Martins, Andre  and
      Srikumar, Vivek",
    booktitle = "Proceedings of the 62nd Annual Meeting of the {A}ssociation for {C}omputational {L}inguistics (Volume 1: Long Papers)",
    month = aug,
    year = "2024",
    address = "Bangkok, Thailand",
    publisher = "Association for Computational Linguistics",
    url = "https://aclanthology.org/2024.acl-long.620/",
    doi = "10.18653/v1/2024.acl-long.620",
    pages = "11521--11567"
}

@inproceedings{smith-etal-2022-im,
    title = "``{I}{'}m sorry to hear that'': Finding New Biases in Language Models with a Holistic Descriptor Dataset",
    author = "Smith, Eric Michael  and
      Hall, Melissa  and
      Kambadur, Melanie  and
      Presani, Eleonora  and
      Williams, Adina",
    editor = "Goldberg, Yoav  and
      Kozareva, Zornitsa  and
      Zhang, Yue",
    booktitle = "Proceedings of the 2022 Conference on Empirical Methods in Natural Language Processing",
    month = dec,
    year = "2022",
    address = "Abu Dhabi, United Arab Emirates",
    publisher = "Association for Computational Linguistics",
    url = "https://aclanthology.org/2022.emnlp-main.625/",
    doi = "10.18653/v1/2022.emnlp-main.625",
    pages = "9180--9211"
}

@misc{stackexchange2024dump,
    title = "{S}tack {E}xchange Data Dump",
    author = "{Stack Exchange, Inc.}",
    howpublished = "\url{https://archive.org/details/stackexchange}",
    year = "2024",
    note = "Licensed CC BY-SA"
}

@inproceedings{tonneau-etal-2024-languages,
    title = "From Languages to Geographies: Towards Evaluating Cultural Bias in Hate Speech Datasets",
    author = {Tonneau, Manuel  and
      Liu, Diyi  and
      Fraiberger, Samuel  and
      Schroeder, Ralph  and
      Hale, Scott A.  and
      R{\"o}ttger, Paul},
    editor = {Chung, Yi-Ling  and
      Talat, Zeerak  and
      Nozza, Debora  and
      Plaza-del-Arco, Flor Miriam  and
      R{\"o}ttger, Paul  and
      Mostafazadeh Davani, Aida  and
      Calabrese, Agostina},
    booktitle = "Proceedings of the 8th Workshop on Online Abuse and Harms ({WOAH} 2024)",
    month = jun,
    year = "2024",
    address = "Mexico City, Mexico",
    publisher = "Association for Computational Linguistics",
    url = "https://aclanthology.org/2024.woah-1.23/",
    doi = "10.18653/v1/2024.woah-1.23",
    pages = "283--311"
}

@inproceedings{tonneau-etal-2025-hateday,
    title = "{H}ate{D}ay: Insights from a Global Hate Speech Dataset Representative of a Day on {T}witter",
    author = {Tonneau, Manuel  and
      Liu, Diyi  and
      Malhotra, Niyati  and
      Hale, Scott A.  and
      Fraiberger, Samuel  and
      Orozco-Olvera, Victor  and
      R{\"o}ttger, Paul},
    editor = "Che, Wanxiang  and
      Nabende, Joyce  and
      Shutova, Ekaterina  and
      Pilehvar, Mohammad Taher",
    booktitle = "Proceedings of the 63rd Annual Meeting of the {A}ssociation for {C}omputational {L}inguistics (Volume 1: Long Papers)",
    month = jul,
    year = "2025",
    address = "Vienna, Austria",
    publisher = "Association for Computational Linguistics",
    url = "https://aclanthology.org/2025.acl-long.115/",
    doi = "10.18653/v1/2025.acl-long.115",
    pages = "2297--2321",
    ISBN = "979-8-89176-251-0"
}

@article{troszynski2017czy,
  title={Czy komputer rozpozna hejtera? Wykorzystanie uczenia maszynowego (ML) w jako{\'s}ciowej analizie danych},
  author={Troszy{\'n}ski, Marek and Wawer, Aleksander},
  doi={10.18778/1733-8069.13.2.04},
  journal={Przegl{\k{a}}d Socjologii Jako{\'s}ciowej},
  volume={13},
  number={2},
  pages={62--80},
  year={2017}
}

@inproceedings{urbanek-etal-2019-learning,
    title = "Learning to Speak and Act in a Fantasy Text Adventure Game",
    author = {Urbanek, Jack  and
      Fan, Angela  and
      Karamcheti, Siddharth  and
      Jain, Saachi  and
      Humeau, Samuel  and
      Dinan, Emily  and
      Rockt{\"a}schel, Tim  and
      Kiela, Douwe  and
      Szlam, Arthur  and
      Weston, Jason},
    editor = "Inui, Kentaro  and
      Jiang, Jing  and
      Ng, Vincent  and
      Wan, Xiaojun",
    booktitle = "Proceedings of the 2019 Conference on Empirical Methods in Natural Language Processing and the 9th International Joint Conference on Natural Language Processing ({EMNLP}-{IJCNLP})",
    month = nov,
    year = "2019",
    address = "Hong Kong, China",
    publisher = "Association for Computational Linguistics",
    url = "https://aclanthology.org/D19-1062/",
    doi = "10.18653/v1/D19-1062",
    pages = "673--683"
}

@misc{vanderburgh2019merits,
  title = {The merits of Universal Language Model Fine-tuning for Small Datasets -- a case with {D}utch book reviews},
  author = {van der Burgh, Benjamin and Verberne, Suzan},
  year = {2019},
  eprint = {1910.00896},
  archivePrefix = {arXiv},
  primaryClass = {cs.IR},
  url = {https://arxiv.org/abs/1910.00896}
}

@inproceedings{vidgen-etal-2021-introducing,
    title = "Introducing {CAD}: the Contextual Abuse Dataset",
    author = "Vidgen, Bertie  and
      Nguyen, Dong  and
      Margetts, Helen  and
      Rossini, Patricia  and
      Tromble, Rebekah",
    editor = "Toutanova, Kristina  and
      Rumshisky, Anna  and
      Zettlemoyer, Luke  and
      Hakkani-Tur, Dilek  and
      Beltagy, Iz  and
      Bethard, Steven  and
      Cotterell, Ryan  and
      Chakraborty, Tanmoy  and
      Zhou, Yichao",
    booktitle = "Proceedings of the 2021 Conference of the {N}orth {A}merican Chapter of the {A}ssociation for {C}omputational {L}inguistics: Human Language Technologies",
    month = jun,
    year = "2021",
    address = "Online",
    publisher = "Association for Computational Linguistics",
    url = "https://aclanthology.org/2021.naacl-main.182/",
    doi = "10.18653/v1/2021.naacl-main.182",
    pages = "2289--2303"
}

@inproceedings{vidgen-etal-2021-learning,
    title = "Learning from the Worst: Dynamically Generated Datasets to Improve Online Hate Detection",
    author = "Vidgen, Bertie  and
      Thrush, Tristan  and
      Waseem, Zeerak  and
      Kiela, Douwe",
    editor = "Zong, Chengqing  and
      Xia, Fei  and
      Li, Wenjie  and
      Navigli, Roberto",
    booktitle = "Proceedings of the 59th Annual Meeting of the {A}ssociation for {C}omputational {L}inguistics and the 11th International Joint Conference on Natural Language Processing (Volume 1: Long Papers)",
    month = aug,
    year = "2021",
    address = "Online",
    publisher = "Association for Computational Linguistics",
    url = "https://aclanthology.org/2021.acl-long.132/",
    doi = "10.18653/v1/2021.acl-long.132",
    pages = "1667--1682"
}

@inproceedings{wang-etal-2021-voxpopuli,
    title = "{V}ox{P}opuli: A Large-Scale Multilingual Speech Corpus for Representation Learning, Semi-Supervised Learning and Interpretation",
    author = "Wang, Changhan  and
      Riviere, Morgane  and
      Lee, Ann  and
      Wu, Anne  and
      Talnikar, Chaitanya  and
      Haziza, Daniel  and
      Williamson, Mary  and
      Pino, Juan  and
      Dupoux, Emmanuel",
    editor = "Zong, Chengqing  and
      Xia, Fei  and
      Li, Wenjie  and
      Navigli, Roberto",
    booktitle = "Proceedings of the 59th Annual Meeting of the {A}ssociation for {C}omputational {L}inguistics and the 11th International Joint Conference on Natural Language Processing (Volume 1: Long Papers)",
    month = aug,
    year = "2021",
    address = "Online",
    publisher = "Association for Computational Linguistics",
    url = "https://aclanthology.org/2021.acl-long.80/",
    doi = "10.18653/v1/2021.acl-long.80",
    pages = "993--1003"
}

@inproceedings{wang2020large,
    title = "A Large-Scale {C}hinese Short-Text Conversation Dataset",
    author = "Wang, Yida and Ke, Pei and Zheng, Yinhe and Huang, Kaili and Jiang, Yong and Zhu, Xiaoyan and Huang, Minlie",
    booktitle = "Natural Language Processing and Chinese Computing (NLPCC 2020)",
    series = "Lecture Notes in Computer Science",
    pages = "91--103",
    year = "2020",
    publisher = "Springer International Publishing",
    doi = "10.1007/978-3-030-60450-9_8"
}

@inproceedings{weld-etal-2021-conda,
    title = "{CONDA}: a {CON}textual Dual-Annotated dataset for in-game toxicity understanding and detection",
    author = "Weld, Henry  and
      Huang, Guanghao  and
      Lee, Jean  and
      Zhang, Tongshu  and
      Wang, Kunze  and
      Guo, Xinghong  and
      Long, Siqu  and
      Poon, Josiah  and
      Han, Caren",
    editor = "Zong, Chengqing  and
      Xia, Fei  and
      Li, Wenjie  and
      Navigli, Roberto",
    booktitle = "Findings of the {A}ssociation for {C}omputational {L}inguistics: {ACL}-{IJCNLP} 2021",
    month = aug,
    year = "2021",
    address = "Online",
    publisher = "Association for Computational Linguistics",
    url = "https://aclanthology.org/2021.findings-acl.213/",
    doi = "10.18653/v1/2021.findings-acl.213",
    pages = "2406--2416"
}

@misc{wikileaks2016clinton,
  title = {Hillary Clinton Email Archive},
  author = {{WikiLeaks}},
  howpublished = {\url{https://wikileaks.org/clinton-emails/}},
  year = {2016},
  note = {Emails released by the U.S. Department of State under FOIA}
}

@misc{wikimedia2026downloads,
  author = {{Wikimedia Foundation}},
  title = {Wikimedia Downloads},
  howpublished = {\url{https://dumps.wikimedia.org}},
  year = {2026}
}

@misc{wikisource2026,
    title = "Wikisource, the Free Library",
    author = "{Wikimedia Foundation}",
    howpublished = "\url{https://wikisource.org/}",
    year = "2026"
}

@inproceedings{wulczyn2017ex,
    title = "Ex Machina: Personal Attacks Seen at Scale",
    author = "Wulczyn, Ellery and Thain, Nithum and Dixon, Lucas",
    booktitle = "Proceedings of the 26th International Conference on World Wide Web",
    series = "WWW '17",
    pages = "1391--1399",
    year = "2017",
    publisher = "International World Wide Web Conferences Steering Committee",
    doi = "10.1145/3038912.3052591"
}

@misc{yang2017ptt,
  title = {{PTT} Gossiping Chinese Corpus},
  author = {Yang, Justin},
  howpublished = {\url{https://github.com/zake7749/Gossiping-Chinese-Corpus}},
  year = {2017}
}

@inproceedings{zhao2024wildchat,
  title={WildChat: 1M Chat{GPT} Interaction Logs in the Wild},
  author={Wenting Zhao and Xiang Ren and Jack Hessel and Claire Cardie and Yejin Choi and Yuntian Deng},
  booktitle={The Twelfth International Conference on Learning Representations},
  year={2024},
  url={https://openreview.net/forum?id=Bl8u7ZRlbM}
}

@inproceedings{zheng2024lmsys,
 author = {Zheng, Lianmin and Chiang, Wei-Lin and Sheng, Ying and Li, Tianle and Zhuang, Siyuan and Wu, Zhanghao and Zhuang, Yonghao and Li, Zhuohan and Lin, Zi and Xing, Eric and Gonzalez, Joseph E. and Stoica, Ion and Zhang, Hao},
 booktitle = {International Conference on Learning Representations},
 editor = {B. Kim and Y. Yue and S. Chaudhuri and K. Fragkiadaki and M. Khan and Y. Sun},
 pages = {22225--22257},
 title = {LMSYS-Chat-1M: A Large-Scale Real-World LLM Conversation Dataset},
 url = {https://proceedings.iclr.cc/paper_files/paper/2024/file/5f9bfdfe3685e4ccdbc0e7fb29cccf2a-Paper-Conference.pdf},
 volume = {2024},
 year = {2024}
}

@inproceedings{elnagar2016brad,
  title = {{BRAD} 1.0: Book Reviews in {A}rabic Dataset},
  author = {Elnagar, Ashraf and Einea, Omar},
  booktitle = {2016 IEEE/ACS 13th International Conference of Computer Systems and Applications (AICCSA)},
  publisher = {IEEE},
  year = {2016},
  month = nov,
  pages = {1--8},
  doi = {10.1109/AICCSA.2016.7945800}
}

@misc{sprakbanken2024flashback,
  author = {{Spr{\aa}kbanken}},
  title = {Flashback: Politik},
  publisher = {Spr{\aa}kbanken},
  year = {2024},
  doi = {10.23695/33B4-K803},
  howpublished = {\url{https://sprakbanken.se/resurser/flashback-politik}},
  note = {Corpus of the politics section of the Flashback forum; CC BY 4.0}
}

@inproceedings{wiegand2018overview,
  title = {Overview of the {GermEval} 2018 Shared Task on the Identification of Offensive Language},
  author = {Wiegand, Michael and Siegel, Melanie and Ruppenhofer, Josef},
  booktitle = {Proceedings of GermEval 2018, 14th Conference on Natural Language Processing (KONVENS 2018)},
  address = {Vienna, Austria},
  publisher = {Austrian Academy of Sciences},
  year = {2018},
  pages = {1--10},
  isbn = {978-3-7001-8435-5},
  url = {https://epub.oeaw.ac.at/8435-5inhalt}
}

@inproceedings{vargas-etal-2022-hatebr,
    title = "{H}ate{BR}: A Large Expert Annotated Corpus of {B}razilian {I}nstagram Comments for Offensive Language and Hate Speech Detection",
    author = "Vargas, Francielle  and
      Carvalho, Isabelle  and
      Rodrigues de G{\'o}es, Fabiana  and
      Pardo, Thiago  and
      Benevenuto, Fabr{\'i}cio",
    booktitle = "Proceedings of the Thirteenth Language Resources and Evaluation Conference",
    month = jun,
    year = "2022",
    address = "Marseille, France",
    publisher = "European Language Resources Association",
    url = "https://aclanthology.org/2022.lrec-1.777/",
    pages = "7174--7183"
}

@misc{jigsaw2017toxic,
  author = {{Jigsaw/Conversation AI}},
  title = {Toxic Comment Classification Challenge},
  year = {2017},
  howpublished = {Kaggle competition, \url{https://www.kaggle.com/c/jigsaw-toxic-comment-classification-challenge}}
}

@inproceedings{lee-etal-2022-k,
    title = "K-{MH}a{S}: A Multi-label Hate Speech Detection Dataset in {K}orean Online News Comment",
    author = "Lee, Jean  and
      Lim, Taejun  and
      Lee, Heejun  and
      Jo, Bogeun  and
      Kim, Yangsok  and
      Yoon, Heegeun  and
      Han, Soyeon Caren",
    booktitle = "Proceedings of the 29th International Conference on Computational Linguistics",
    month = oct,
    year = "2022",
    address = "Gyeongju, Republic of Korea",
    publisher = "International Committee on Computational Linguistics",
    url = "https://aclanthology.org/2022.coling-1.311/",
    pages = "3530--3538"
}

@inproceedings{jeong-etal-2022-kold,
    title = "{KOLD}: {K}orean Offensive Language Dataset",
    author = "Jeong, Younghoon  and
      Oh, Juhyun  and
      Lee, Jongwon  and
      Ahn, Jaimeen  and
      Moon, Jihyung  and
      Park, Sungjoon  and
      Oh, Alice",
    editor = "Goldberg, Yoav  and
      Kozareva, Zornitsa  and
      Zhang, Yue",
    booktitle = "Proceedings of the 2022 Conference on Empirical Methods in Natural Language Processing",
    month = dec,
    year = "2022",
    address = "Abu Dhabi, United Arab Emirates",
    publisher = "Association for Computational Linguistics",
    url = "https://aclanthology.org/2022.emnlp-main.744/",
    doi = "10.18653/v1/2022.emnlp-main.744",
    pages = "10818--10833"
}

@inproceedings{mulki-etal-2019-l,
    title = "{L}-{HSAB}: A {L}evantine {T}witter Dataset for Hate Speech and Abusive Language",
    author = "Mulki, Hala  and
      Haddad, Hatem  and
      Bechikh Ali, Chedi  and
      Alshabani, Halima",
    editor = "Roberts, Sarah T.  and
      Tetreault, Joel  and
      Prabhakaran, Vinodkumar  and
      Waseem, Zeerak",
    booktitle = "Proceedings of the Third Workshop on Abusive Language Online",
    month = aug,
    year = "2019",
    address = "Florence, Italy",
    publisher = "Association for Computational Linguistics",
    url = "https://aclanthology.org/W19-3512/",
    doi = "10.18653/v1/W19-3512",
    pages = "111--118"
}

@inproceedings{NEURIPS2022_a7c4163b,
 author = {Gupta, Vikram and Roychowdhury, Sumegh and Das, Mithun and Banerjee, Somnath and Saha, Punyajoy and Mathew, Binny and Vanchinathan, Hastagiri Prakash and Mukherjee, Animesh},
 booktitle = {Advances in Neural Information Processing Systems},
 doi = {10.52202/068431-1898},
 editor = {S. Koyejo and S. Mohamed and A. Agarwal and D. Belgrave and K. Cho and A. Oh},
 pages = {26176--26191},
 publisher = {Curran Associates, Inc.},
 title = {Multilingual Abusive Comment Detection at Scale for Indic Languages},
 url = {https://proceedings.neurips.cc/paper_files/paper/2022/file/a7c4163b33286261b24c72fd3d1707c9-Paper-Datasets_and_Benchmarks.pdf},
 volume = {35},
 year = {2022}
}

@inproceedings{zampieri-etal-2019-predicting,
    title = "Predicting the Type and Target of Offensive Posts in Social Media",
    author = "Zampieri, Marcos  and
      Malmasi, Shervin  and
      Nakov, Preslav  and
      Rosenthal, Sara  and
      Farra, Noura  and
      Kumar, Ritesh",
    editor = "Burstein, Jill  and
      Doran, Christy  and
      Solorio, Thamar",
    booktitle = "Proceedings of the 2019 Conference of the {N}orth {A}merican Chapter of the {A}ssociation for {C}omputational {L}inguistics: Human Language Technologies, Volume 1 (Long and Short Papers)",
    month = jun,
    year = "2019",
    address = "Minneapolis, Minnesota",
    publisher = "Association for Computational Linguistics",
    url = "https://aclanthology.org/N19-1144/",
    doi = "10.18653/v1/N19-1144",
    pages = "1415--1420"
}

@article{trajano2023olidbr,
  title = {{OLID-BR}: Offensive Language Identification Dataset for {B}razilian {P}ortuguese},
  author = {Trajano, Douglas and Bordini, Rafael H. and Vieira, Renata},
  journal = {Language Resources and Evaluation},
  volume = {58},
  number = {4},
  pages = {1263--1289},
  year = {2024},
  publisher = {Springer},
  doi = {10.1007/s10579-023-09657-0}
}

@inproceedings{mubarak-etal-2020-overview,
    title = "Overview of {OSACT}4 {A}rabic Offensive Language Detection Shared Task",
    author = "Mubarak, Hamdy  and
      Darwish, Kareem  and
      Magdy, Walid  and
      Elsayed, Tamer  and
      Al-Khalifa, Hend",
    editor = "Al-Khalifa, Hend  and
      Magdy, Walid  and
      Darwish, Kareem  and
      Elsayed, Tamer  and
      Mubarak, Hamdy",
    booktitle = "Proceedings of the 4th Workshop on Open-Source {A}rabic Corpora and Processing Tools, with a Shared Task on Offensive Language Detection",
    month = may,
    year = "2020",
    address = "Marseille, France",
    publisher = "European Language Resources Association",
    url = "https://aclanthology.org/2020.osact-1.7/",
    pages = "48--52",
    language = "eng",
    ISBN = "979-10-95546-51-1"
}

@inproceedings{ptaszynski2019results,
  title = {Results of the {PolEval} 2019 Shared Task 6: First Dataset and Open Shared Task for Automatic Cyberbullying Detection in {P}olish {T}witter},
  author = {Ptaszynski, Michal and Pieciukiewicz, Agata and Dyba{\l}a, Pawe{\l}},
  editor = {Ogrodniczuk, Maciej and Kobyli{\'n}ski, {\L}ukasz},
  booktitle = {Proceedings of the {PolEval} 2019 Workshop},
  publisher = {Institute of Computer Science, Polish Academy of Sciences},
  address = {Warsaw, Poland},
  year = {2019},
  pages = {89--110},
  isbn = {978-83-63159-28-3},
  url = {http://2019.poleval.pl/files/poleval2019.pdf}
}

@inproceedings{assenmacher2021rpmod,
  author = {Assenmacher, Dennis and Niemann, Marco and M{\"u}ller, Kilian and Seiler, Moritz and Riehle, Dennis and Trautmann, Heike},
  title = {{RP-Mod} \& {RP-Crowd}: Moderator- and Crowd-Annotated {G}erman News Comment Datasets},
  booktitle = {Proceedings of the Neural Information Processing Systems Track on Datasets and Benchmarks},
  editor = {J. Vanschoren and S. Yeung},
  volume = {1},
  year = {2021},
  url = {https://datasets-benchmarks-proceedings.neurips.cc/paper_files/paper/2021/file/c9e1074f5b3f9fc8ea15d152add07294-Paper-round2.pdf}
}

@misc{belchikov2019russian,
  author = {Belchikov, Anatoly},
  title = {Russian Language Toxic Comments},
  year = {2019},
  howpublished = {Kaggle dataset, \url{https://www.kaggle.com/datasets/blackmoon/russian-language-toxic-comments}},
  note = {Labelled comments from 2ch.hk and pikabu.ru; GPL 2}
}

@inproceedings{hartvigsen-etal-2022-toxigen,
    title = "{T}oxi{G}en: A Large-Scale Machine-Generated Dataset for Adversarial and Implicit Hate Speech Detection",
    author = "Hartvigsen, Thomas  and
      Gabriel, Saadia  and
      Palangi, Hamid  and
      Sap, Maarten  and
      Ray, Dipankar  and
      Kamar, Ece",
    editor = "Muresan, Smaranda  and
      Nakov, Preslav  and
      Villavicencio, Aline",
    booktitle = "Proceedings of the 60th Annual Meeting of the {A}ssociation for {C}omputational {L}inguistics (Volume 1: Long Papers)",
    month = may,
    year = "2022",
    address = "Dublin, Ireland",
    publisher = "Association for Computational Linguistics",
    url = "https://aclanthology.org/2022.acl-long.234/",
    doi = "10.18653/v1/2022.acl-long.234",
    pages = "3309--3326"
}

@inproceedings{blodgett-etal-2016-demographic,
    title = "Demographic Dialectal Variation in Social Media: A Case Study of {A}frican-{A}merican {E}nglish",
    author = "Blodgett, Su Lin  and
      Green, Lisa  and
      O{'}Connor, Brendan",
    editor = "Su, Jian  and
      Duh, Kevin  and
      Carreras, Xavier",
    booktitle = "Proceedings of the 2016 Conference on Empirical Methods in Natural Language Processing",
    month = nov,
    year = "2016",
    address = "Austin, Texas",
    publisher = "Association for Computational Linguistics",
    url = "https://aclanthology.org/D16-1120/",
    doi = "10.18653/v1/D16-1120",
    pages = "1119--1130"
}

@article{mekacher2022voat,
  title = {``{I} Can't Keep It Up.'' A Dataset from the Defunct {V}oat.co News Aggregator},
  author = {Mekacher, Amin and Papasavva, Antonis},
  journal = {Proceedings of the International AAAI Conference on Web and Social Media},
  volume = {16},
  number = {1},
  pages = {1302--1311},
  year = {2022},
  publisher = {AAAI},
  doi = {10.1609/icwsm.v16i1.19382}
}

@misc{hartmann2026mismeasure,
    title = "The Mismeasure of Toxicity: Most Published Scores Cannot Be Identified, Reproduced, or Validated",
    author = "Hartmann, David  and
      Luther, Anna Ricarda  and
      Seiling, LK  and
      Staufer, Dimitri  and
      Tonneau, Manuel  and
      Batzner, Jan",
    year = "2026",
    eprint = "2612.13623",
    archivePrefix = "arXiv",
    primaryClass = "cs.CL",
    url = "https://arxiv.org/abs/2612.13623"
}

@inproceedings{pozzobon2023challenges,
    title = "On the Challenges of Using Black-Box {API}s for Toxicity Evaluation in Research",
    author = "Pozzobon, Luiza  and
      Ermis, Beyza  and
      Lewis, Patrick  and
      Hooker, Sara",
    editor = "Bouamor, Houda  and
      Pino, Juan  and
      Bali, Kalika",
    booktitle = "Proceedings of the 2023 Conference on Empirical Methods in Natural Language Processing",
    month = dec,
    year = "2023",
    address = "Singapore",
    publisher = "Association for Computational Linguistics",
    url = "https://aclanthology.org/2023.emnlp-main.472/",
    doi = "10.18653/v1/2023.emnlp-main.472",
    pages = "7595--7609"
}

@article{liang2023holistic,
    title = "Holistic Evaluation of Language Models",
    author = "Liang, Percy  and
      Bommasani, Rishi  and
      Lee, Tony  and
      Tsipras, Dimitris  and
      others",
    journal = "Transactions on Machine Learning Research",
    year = "2023",
    url = "https://arxiv.org/abs/2211.09110"
}
